\documentclass[a4paper,fleqn]{cas-dc}
\usepackage[authoryear]{natbib}
\usepackage{textcomp}
\usepackage{amsmath}
\newcommand{\tabsmall}{\fontsize{9}{11}\selectfont}
\ExplSyntaxOn
\cs_set:Npn \__first_footerline: { { \small \sffamily \__short_authors: } }
\cs_set:Npn \__first_foot: { \parbox[t]{\textwidth}{ \rule{\textwidth}{.2pt}\\ \__first_footerline: \hfill Page~\thepage } }
\cs_set_eq:NN \__cas_foot: \__first_foot:
\ExplSyntaxOff
\usepackage[section]{placeins}
\usepackage{graphicx}
\usepackage{makecell}
\newcommand{\dg}{\textdegree}

\begin{document}
\let\WriteBookmarks\relax
\def\floatpagepagefraction{1}
\def\textpagefraction{.001}

\shorttitle{Relief inversion in Sentinel-1 height estimates}
\shortauthors{M. Tarif et~al.}

\title [mode = title]{Radar illumination direction predicts relief inversion in Sentinel-1 height estimates across map grids}

\author[1]{Mehran Tarif}[orcid=0009-0003-0951-1800]
\cormark[1]
\ead{mehran.tarifhokmabadi@univr.it}
\credit{Conceptualization, Methodology, Software, Data curation, Formal analysis, Investigation, Visualization, Writing -- original draft, Writing -- review \& editing}

\author[1]{Fatemeh Moradi}[orcid=0009-0001-6077-7503]
\credit{Methodology, Data curation, Investigation, Validation, Writing -- review \& editing}

\author[2]{Mohammadhossein Homaei}[orcid=0000-0002-6108-6632]
\credit{Writing -- review \& editing}

\author[1]{Davide Quaglia}[orcid=0000-0002-0775-939X]
\credit{Supervision, Project administration, Funding acquisition, Writing -- review \& editing}

\affiliation[1]{organization={Department of Computer Science, University of Verona}, addressline={Strada le Grazie 15}, city={Verona}, postcode={37134}, country={Italy}}
\affiliation[2]{organization={Department of Computer Systems and Telematics Engineering, University of Extremadura}, addressline={Av. Universidad s/n}, city={C\'aceres}, postcode={10003}, country={Spain}}

\cortext[1]{Corresponding author}

\begin{abstract}
TerraMind, a generative model, estimates heights from a single Sentinel-1 image. We show that the direction from which the radar illuminates the image, known from the orbit and the map grid, predicts where these heights are inverted: where the radar stands clearly in the upper half of the image. On north-up images the light of Sentinel-1 never comes from there, which hides the error.
A north--south mirror lowers the share with the right sign from at least 99.6\% to at most 1.9\%. On scenes resampled from UTM to the Equi7 grid this happens without mirroring. In twelve regions with the light 15\dg{} to 45\dg{} above the horizontal line, 0 of 72 places are right, each from another overpass, against 71 of 72 for the same scenes on UTM (Equi7, three more regions: 0 of 144).
Mirroring image and answer corrects all these signs. A U-Net and heads on two frozen encoders make the same error when trained on north-up images; a U-Net trained on images lit from the upper half makes the opposite one. Mirrors and turns in training do not help if they keep the light in the lower half; with all of them the error is no longer systematic.
With the radar direction too, at least 99.6\% of the images and all places are right. Without mirrors and turns the direction was enough for nine of ten U-Nets, though some gave weak relief. The evidence comes from one published model, one satellite and our resampling to Equi7.
\end{abstract}

\begin{keywords}
Sentinel-1 \sep Synthetic aperture radar \sep Digital elevation model \sep Foundation model \sep Shape from shading \sep Map projection
\end{keywords}

\maketitle

\section{Introduction}
\label{sec:intro}

A side-looking radar lights the ground from one side. Slopes that face the radar are bright and slopes that face away are dark, so a radar image of mountains resembles a shaded relief map
whose light source stands where the radar stood. It is not one: steep slopes are also foreshortened, folded over (layover) or hidden (shadow). This shading has long been used to estimate heights from single radar images \citep{frankot1990,toutin2000}, and deep networks now do the same from
very-high-resolution images \citep{recla2022} and from Sentinel images \citep{costante2018}. Most recently, heights have become one of the outputs of large generative models of Earth observation data. TerraMind
\citep{terramind} takes a Sentinel-1 image and draws a height map of the same ground, without any height as input.

Shading alone does not fix the relief. A ridge lit from the left and a valley lit from the right give the same picture, and a reader who does not know where the light comes from can see either. People solve this by assuming that
light comes from above \citep{ramachandran1988,sun1998}, and they misread shaded maps and satellite images when it does not \citep{bernabe2015,biland2017,saraf2011}. For a radar image the direction of the light is known from the orbit and the map grid. But it is usually not given to the network. The question of this paper is what a network does instead.

\begin{figure}[pos=t]
\centering
\includegraphics[width=\linewidth]{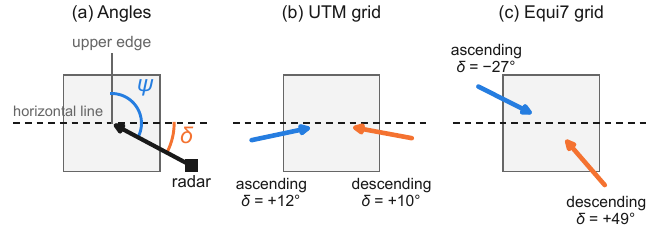}
\caption{Direction of the light in the image. (a) The direction $\psi$ of the light, clockwise from the upper edge of the image, and its angle $\delta$ below the horizontal line. (b, c) Where the light of Sentinel-1 comes from in Yukon, medians over 48 places. The arrows point from the radar to the ground. On the UTM grid both passes light the
image from the lower half ($\delta>0$); on the Equi7 grid the ascending pass lights it from the upper half ($\delta<0$).}
\label{fig:light}
\end{figure}

The orbit of Sentinel-1 makes this question sharp. The satellites always look to the right of a near-polar track \citep{torres2012}. On a north-up image the light therefore comes from the left on ascending passes and from the right on descending passes, and in
both cases from slightly \emph{below} the horizontal line through the image (Fig.~\ref{fig:light}). Between 60\dg{} south and 60\dg{} north, in the images that we use, it lies 7 to 19\dg{} below this line. The geometry of the orbit keeps it at least about 6\dg{} below at all latitudes up to 80\dg, so no north-up image of Sentinel-1 up to that latitude is lit from the upper half. A network that is trained on such images can find the side of the light from the
direction of the shading alone, by a rule that is always right in the training data: of the two possible positions of the radar, take the lower one. The rule fails as soon as the image is mirrored, turned, or put on a map grid whose upper edge does not point north. Such
grids are in regular use. The Equi7 grid \citep{bauer2014}, for example, carries a global backscatter model \citep{bauer2021} and the global flood monitoring service of the
Copernicus programme \citep{wagner2026}. Mirrors and quarter turns are also a common way of enlarging the training data; the published fine-tuning configurations of TerraMind apply them
to Sentinel-1 images.\footnote{\raggedright\url{https://github.com/IBM/terramind}, folder \texttt{configs}, transform \texttt{albumentations.D4}, read on 23 December 2026.}

If networks follow this rule, the direction of the radar in the image, which is known from the orbit and the map grid, predicts where their relief comes out inverted. We test this on TerraMind as published and on networks that we train ourselves:
\begin{enumerate}
\item We show that TerraMind draws relief with the right sign when the light comes from the lower half of the image and upside down when it comes from the upper half, on mirrored images, on images turned to
directions between 15\dg{} and 60\dg{} from the horizontal line, and on scenes resampled to the Equi7 grid. On that grid, geometry predicts in advance which region and which pass fail.
\item We give a repair without training that needs only the direction of the radar, and show that bringing the image back to a north-up grid works as well.
\item We show for networks of our own that the light in the training images, which always comes from the lower half, leads to the error, that images lit from the upper half lead to the opposite error, and that the direction of the radar as an input, with mirrors and turns in training, removes it.
\item We show that the image itself, as delivered after terrain correction, holds a cue that settles the sign of the relief and that networks can learn it without any pretraining on heights.
\item We compute, from geometry alone, on which part of the land and on which map grids the error can occur, and point to a satellite for which it is expected, but not tested, on north-up images.
\item We also report the tests that failed or gave no verdict; for example, the error could not be tested on a published Equi7 product.
\end{enumerate}

The decision rules were specified in a project log before the results concerned were seen, with two exceptions that are named in Section~\ref{sec:grid}.

\section{Related work}
\label{sec:related}

\paragraph{Heights from radar images}
Heights can be taken from pairs of radar images by interferometry or radargrammetry, and from single images by shape from shading, often called radarclinometry \citep{toutin2000}. \citet{frankot1990} adapted shape from shading to radar images; the position of the radar is
an input of such methods. In deep learning, \citet{costante2018} estimated height maps from single Sentinel images with an encoder--decoder, and \citet{recla2022} estimated heights of urban areas from single very-high-resolution images. \citet{mitchell2026} trained a dense prediction transformer on images from all over the world; in their view it reads geometric distortions and texture. We do not propose another height estimator. We ask what such networks assume about the light when nobody tells them, and test how the known direction of the radar can correct or prevent the resulting error.

\paragraph{The assumed position of the light source}
The ambiguity between relief and light is a property of shading and not of a method \citep{belhumeur1999}. People settle it by assuming light from above \citep{ramachandran1988}, somewhat from the left \citep{sun1998}. In cartography the consequence is known as relief
inversion or terrain reversal: in satellite images with the light from the south, many readers see valleys as ridges \citep{bernabe2015,saraf2011}, and the best direction of the light for relief maps has been measured \citep{biland2017}. Training data can carry such an assumption into a network: \citet{han2024} trained a model for shape from shading on synthetic images, and when 80\% of them were lit from above, its answers to an ambiguous image shifted towards one of the convex and concave readings. In related work we found that 17 of 21 monocular depth foundation models behaved as if the light came from above when tested on orbital images of Mars \citep{tarif2026}. Here we observe the opposite bias in TerraMind and reproduce it in networks trained on north-up Sentinel-1 images without the direction of the radar. The orbit and the map grid let us predict where it inverts the relief. Controlled experiments with a U-Net show that, when the network is not told the direction of the radar, mirroring the training images north--south reverses the bias.

\paragraph{Foundation models for Earth observation and their image transforms}
TerraMind \citep{terramind} is trained on TerraMesh \citep{terramesh}, which holds aligned Sentinel-1, Sentinel-2, height and other layers, and can generate any of them from any other. Copernicus-FM \citep{copernicusfm} is trained by filling in hidden patches of data from all
Copernicus Sentinel missions and of a height model. SSL4EO-S12 \citep{ssl4eo} provides encoders trained on Sentinel-1 alone. Other models use heights as a training target \citep{thor} or generate them \citep{copgen}. These models differ in how they transform images during training: Copernicus-FM mirrors them east--west only,
while the public training code of THOR also mirrors them north--south. For the classification of aircraft in radar images, \citet{pulella2024} found that the acquisition geometry plays the primary role in how well a network generalises. For radar images, not every transform gives an image that the sensor could have taken. An east--west mirror does, because it exchanges the two passes; a north--south
mirror puts the radar where Sentinel-1 never is. \citet{zhu2021} warn that turning radar images gives images that no radar would record, and \citet{building2022} found that vertical flips and quarter turns gave the worst results of all transforms that they tried for the segmentation of buildings. We measure
the other side of this question: what a network takes for granted when such transforms are left out. More generally, a rule that holds throughout the training data but not
outside it is called a shortcut \citep{geirhos2020}. Here the shortcut can be written down before the network is trained.

\section{Materials and methods}
\label{sec:methods}

\subsection{The direction of the light}
\label{sec:light}

We call the direction from the ground to the radar the direction of the light; it plays the part of the illumination azimuth of an optical image. Let $\psi$ be this direction, clockwise from the upper edge of the image, and let $\delta$ be the angle by which the light lies below the horizontal line through the image:
$\delta=\psi-90$\dg{} if the light comes from the right side ($\psi\le180$\dg) and $\delta=270$\dg$-\psi$ if it comes from the left. A positive $\delta$ means the lower half of the image and a negative $\delta$ the upper half. We compute $\psi$ from the orbit, the pass, the position of the place, its distance from the track, and the convergence of the map grid (formula in Section~S4). For the images from TerraMesh, whose distance from the track we do not know, 500\,km is used; over the whole swath $\delta$ varies by about 5\dg{} at 60\dg{} latitude. No image and no height enters this computation. It agrees with the images: brightness rises where the ground climbs away from the computed position of the radar (Table~S3); the angle read from the brightness leans by 2 to 5\dg{} to the south, for a reason that we do not know (Section~S6).

An east--west mirror of the image (E) keeps $\delta$ and exchanges the two sides. A north--south mirror (N) and a half turn (R) change its sign. The untouched image is called O. Image and true heights are always transformed together, so there is a right answer for every image.

\subsection{TerraMind}

We use the published model \texttt{terramind\_v1\_base\_generate} \citep{terramind} through TerraTorch 1.2.17 \citep{terratorch} with the settings of its model card: Sentinel-1 ground range detected (GRD) images in, heights out. The input has two bands (VV and VH, in dB) and $224\times224$ pixels of 10\,m (8.3\,m in the turned images). The model receives neither position nor pass nor direction of the radar. Four answers with different random seeds are averaged; for turned images, and for images made of two parts or of several dates, one answer is used. The heights pass through a learned tokenizer. As a control, true heights are sent through it and must keep their sign.

\subsection{Images}
\label{sec:data}

\paragraph{Mirrored and turned images}
Sentinel-1 GRD images and Copernicus DEM heights \citep{copdem} come from the validation part of TerraMesh \citep{terramesh}, from the tiles that go back to SSL4EO-S12, between 60\dg{} south and 60\dg{} north. Mirrored images: 1{,}080 images from 200 cells of $0.1\times0.1$\dg{} with a relief (5th to 95th percentile of the heights after removing a plane) of at least 100\,m. Turned images: the light is moved through the whole circle in steps of 15\dg{} with one bilinear interpolation, and the answer is scored in a disc that holds the same ground at every direction. A first run on such images failed one of its controls (Section~\ref{sec:angle}), so we report a second run, decided by 140 images from 27 cells that no earlier step had used (set F). A set of 199 images from known cells (set D) was only not allowed to disagree; it is no independent evidence, because 195 of its images are images of the first test.

\paragraph{The same scenes on two map grids}
The Equi7 grid \citep{bauer2014} divides the land into continental azimuthal equidistant projections. Far from the centre of a projection its upper edge no longer points north, and geometry says which pass is lit from the upper half of the image. We read Sentinel-1 GRD scenes from Google Earth Engine \citep{gorelick2017} in their own UTM pixels. The provider has corrected their terrain geometry with SRTM heights, and beyond 60\dg{} of latitude with ASTER heights.\footnote{\url{https://developers.google.com/earth-engine/guides/sentinel1}, read on 25 December 2026.} We made two versions with one bilinear interpolation each, one on the UTM grid and one on the Equi7 grid. The two versions come from the same measurement and are centred on the same place; their corners differ because the grids are turned against each other. Scored afterwards on a nearly common disc of 1\,km radius, the independent scenes in the pass lit from the upper half keep every count of right signs, on both grids and after the mirror (Section~S16). No finished Equi7 product was used here. All places have a relief of at least 100\,m and little snow, ice or water \citep{worldcover}.

\emph{Three regions, many places.} Yukon (Ogilvie Mountains), the north of Iceland and the middle of Kamchatka were chosen from the geometry (light 15\dg{} to 60\dg{} from the horizontal line, the range in which the turned images had given clear answers) and from the list of scenes, before any image was seen. Each has 48 test places. The places lie close together, so only 17 scenes from 13 overpasses in the summer of 2023 cover them.

\emph{Twelve regions, independent scenes.} Because of this we added a second test. It uses twelve further regions on three continental grids of Equi7 (Table~\ref{tab:fresh}), chosen from the geometry, the relief and the list of scenes alone, with 6 places each, at least 20\,km apart. In the pass lit from the upper half every one of the 72 places comes from another overpass, in the summer of 2021. The other pass and both passes on UTM are the controls. The rules were fixed before the places were chosen and the places before the first image was requested.

\paragraph{Images for the networks that we train}
From the same TerraMesh tiles, with relief of at least 40\,m, 1{,}824 images serve for training, 448 for tuning and 936 for testing; the nearest tiles of two parts are 27\,km apart. Accuracy is read on the 448 test images with relief of at least 100\,m (79 cells in 55 groups) and on the places of both tests on the grids. TerraMind had read 349 of these images, and all places on the grids, in its own tests and gates: the networks had not seen them, but answers of TerraMind on them were known.

\subsection{The repair}
\label{sec:repair}

The repair uses only $\delta$. If $\delta<0$, the image is mirrored north--south, given to the model, and the answer is mirrored back. If $\delta\ge0$, nothing is changed. On our own mirrored images this would simply give back the original image, so the repair is tested on the Equi7 versions only.

\subsection{Networks trained by us}
\label{sec:nets}

Two kinds of network estimate the relief of an image, that is, its heights after removing a plane, divided by their spread. The first is a U-Net \citep{ronneberger2015} with a ResNet-18 encoder \citep{he2016} and random initial weights. The second is a small convolutional head on an encoder that is kept fixed: Copernicus-FM base \citep{copernicusfm}, a vision transformer \citep{dosovitskiy2021} that saw Sentinel-1 images with east--west mirrors only and also a height model, or a masked autoencoder \citep{he2022} that \citet{ssl4eo} trained on Sentinel-1 images of SSL4EO-S12 and nothing else. Two more encoders of the first plan, THOR \citep{thor} and Galileo, were left out when the results of the U-Net were known, and nothing was computed with them.

All are trained with the mean squared error for 40 epochs \citep[AdamW,][]{loshchilov2019} with three random seeds each; the answer of a method is the mean of the three height maps (details in Section~S5). The training differs only in what is done to the images, always together with their heights: \emph{as they are}; \emph{east--west mirror\nocorr}; \emph{all mirrors and turns}, the eight combinations of mirrors and quarter turns that are often called D4 augmentation; and the last \emph{plus the direction of the radar}, where $\sin\psi$ and $\cos\psi$ are further inputs. As a control, the networks that are given the direction are also told the opposite one. Several networks were added after earlier results were known, each with a rule fixed before its training: the head on Copernicus-FM with the direction, a training of four times the length (160 epochs), the head on SSL4EO-S12, and three controls for the U-Net: images \emph{all mirrored north--south}; mirrors and turns that keep the light of an image in the \emph{lower half only}; and \emph{images as they are plus the direction}. Table~S13 lists all these networks and when they were added.

Before the test images were opened, the networks trained on images as they are and the three controls had to read at least 80\% of the tuning images right. The others had no such gate; the U-Net with all mirrors and turns would not have passed it after 40 epochs (77.5\%, counted after the tests).

A network trained with the squared error answers with the mean of what it holds possible, so a network that cannot tell the relief from its mirror image in height gives a faint answer. We therefore also report the size of the answers: the standard deviation of the estimated heights over that of the true heights, without their planes. Answers with a median size below 0.20 count as taking no side; no label changes for any limit from 0 to 0.26.

\subsection{Scores}
\label{sec:scores}

Table~\ref{tab:terms} lists the terms used below. The score of an image is the correlation $r$ between the estimated and the true heights, both without their plane. The sign is \emph{right} if $r>0$; a flat answer counts as not right. For a set of images we give the share of right signs and the median of $r$; $|\tilde r|$ is the absolute value of this median. The set is labelled right if the share is at least 0.60 and its confidence interval lies above 0.5, inverted if the mirror image of this holds, and unclear otherwise. Intervals are 97.5\% intervals, because the two passes are always judged side by side. They come from 10{,}000 bootstrap samples of whole cells or groups of cells, blocks of neighbouring places or, for the independent scenes, overpasses, because images of one place are not independent \citep{cameron2008}; Table~S7 gives them for TerraMind. Before a label is given, relief must have been found at all: the median of the single values $|r|$ must exceed by at least 0.10 the same median for the heights of another place.

\begin{table}[pos=!t]
\centering
\caption{Terms used for the tests.}
\label{tab:terms}
\footnotesize
\begin{tabular}{@{}lp{.6\linewidth}@{}}
\toprule
Term & Meaning \\
\midrule
Light & Direction from the ground to the radar \\
The line & Horizontal line through the image; $\delta$ is the angle of the light below it \\
Place & Ground of one image in the tests on the two grids \\
Combination & One region, pass and grid \\
Right sign & Estimated and true heights correlate positively, $r>0$ \\
Size & Standard deviation of the estimated heights over that of the true heights \\
Right, inverted, unclear & Labels of a set of images, from the share of right signs and its interval \\
No relief found & $|r|$ is not clearly larger than for the heights of another place \\
No side taken & Relief found, but the median size is below 0.20 \\
\bottomrule
\end{tabular}
\end{table}

\subsection{Rules specified in advance}
\label{sec:rules}

For every test on images, the images, the scores, the gates and the rule for each possible outcome were specified in advance in a project log, with a prediction of the outcome (Table~S4) before the test images were scored. This is not a registration with an external service, and readers cannot verify the order, because the log and the original rules are not released. What we release is an account of all tests that was written from them afterwards (\texttt{ANALYSIS\_PLAN.md}). No rule was changed after a result of the same test had been seen; when a test failed, it kept its result. One test was specified again after a gate had failed (Section~\ref{sec:grid}). Additions were written down before the results concerned were seen, with two exceptions that are named in Section~\ref{sec:grid}. Tables~S1 and~S2 give the outcome of every test and the rules of those that were run. Analyses made after seeing results are marked.

\section{Results}
\label{sec:results}

\subsection{A north--south mirror turns the relief upside down}
\label{sec:mirrors}

On untouched images TerraMind draws relief with the right sign almost without exception (Table~\ref{tab:s1}). The east--west mirror changes almost nothing. After a north--south mirror or a half turn at most 1.9\% of the images are right, against at least 99.6\% for the two conditions with the light from the lower half. The shape of the relief is still found: the median correlation keeps its size of about 0.98 and only changes its sign, so the answer is a clean relief with ridges and valleys exchanged. The sign is not a matter of chance, since repeated answers for the same image agree in it whenever they show relief, and the tokenizer keeps the sign of the true heights in at least 99.5\% of the images in all four conditions. This speaks for an error in the step from the radar image to the height tokens. The tokens that the model makes itself were not tested apart.

\begin{table}[pos=!t]
\centering
\caption{TerraMind on mirrored images. Images with the right sign of relief (\%), median $r$ in brackets. O: untouched; E: east--west mirror; N: north--south mirror; R: half turn. In O and E the light comes from the lower half of the image, in N and R from the upper half.}
\label{tab:s1}
\scriptsize
\setlength{\tabcolsep}{1.6pt}
\renewcommand{\arraystretch}{1.1}
\begin{tabular}{@{}lrrcccc@{}}
\toprule
Pass & Images & Cells & O & E & N & R \\
\midrule
Ascending  & 531 & 146 & 99.6 (0.98) & 99.6 (0.98) & 1.9 ($-0.97$) & 0.8 ($-0.97$) \\
Descending & 549 & 141 & 100.0 (0.98) & 99.8 (0.98) & 0.2 ($-0.97$) & 0.4 ($-0.97$) \\
\bottomrule
\end{tabular}
\end{table}

\subsection{What counts is the half of the image that the light comes from}
\label{sec:angle}

A first run with turned images gave no verdict: 206 of 230 images were right in one of its controls, one fewer than required. Even without this failure it would not have met the wider rule that we had expected for all angles, because the relief was too weak to count as found when the light was vertical. The range of 15\dg{} to 60\dg{} from the horizontal line was chosen from this run (numbers in Section~S9). A second run had this narrower rule and a fairer control, which passed.

\begin{figure*}[pos=!t]
\centering
\includegraphics[width=.8\textwidth]{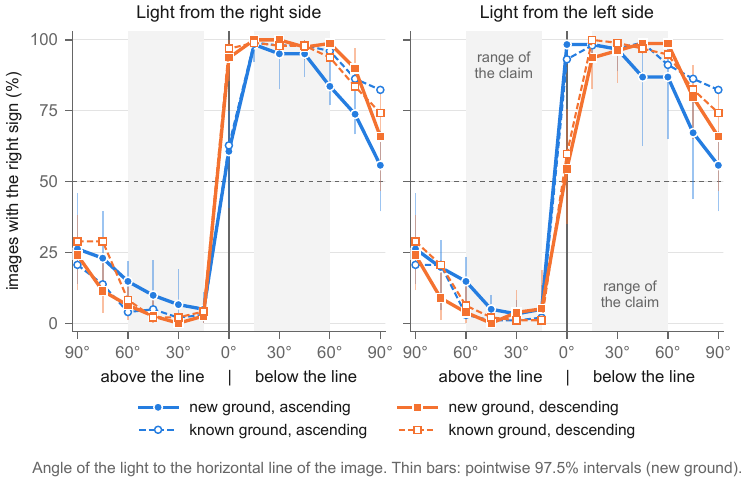}
\caption{Sign of the relief against the angle of the light. Share of images on which TerraMind gives the right sign of relief, against the angle of the light to the horizontal line of the image. Left: light from the right side; right: light from the left side. Grey: the range of the claim, fixed before this run and chosen from the first one. Most of the images from known ground are images of Table~\ref{tab:s1}.}
\label{fig:angle}
\end{figure*}

Figure~\ref{fig:angle} shows its result. Between 15\dg{} and 60\dg{} from the line, TerraMind is right in 83.6 to 100.0\% of the new images (set F) with the light in the lower half and in 0.0 to 14.8\% with the light in the upper half. All 32 combinations of angle, side and pass have the label that the rule predicts. Closer to the line and beyond 60\dg{} the turned images give no claim. Near the line the two sides differ. Exactly on it, light from the side where the radar of that pass really stands is read right in 93.1 to 98.4\%, light from the other side in 54.4 to 62.7\% (Table~S9). In the first run, light from the natural side was still read right in 87.0 and 88.7\% of the images when it stood 2.5\dg{} \emph{above} the line; at 5\dg{} above it the labels are unclear, and at 7.5\dg{} the relief is inverted (Table~S10). So something weaker than the half of the image also takes part. Most of the natural angles of Sentinel-1 lie within 15\dg{} of the line; there the evidence is that of Section~\ref{sec:mirrors}, with exact mirrors.

The relief is read from fine detail, below about 160\,m: when the coarse and the fine part of an image are mirrored differently, the sign follows the fine part (Table~S11). What in the fine part gives the direction, we could not establish. Five attempts to separate shading from grain gave no reading, and neither did a test with three dates of the same ground, in which both mixtures of a mirrored and an unmirrored part were read right (Section~S10). Looking at it afterwards, we only take from this that slopes which stay the same between dates do not describe all that the model reads.

\subsection{It happens on a real map grid}
\label{sec:grid}

The mirrored and turned images were made to provoke the error. On the Equi7 grid nobody mirrors an image, but the grid itself turns it. There are two tests. We report the stronger one first; it was added later, with its rules fixed before its places were chosen.

\emph{Twelve regions, independent scenes.} In each region the geometry says which pass will fail. Of the 72 places, each seen from another overpass and with the light 15\dg{} to 45\dg{} above the horizontal line, none is right: 71 are upside down and one answer is flat (Table~\ref{tab:fresh}). The same scenes on UTM are right at 71 of 72 places. The other pass is right at all 64 places on Equi7 where its light lies in the range of the rule, and at 70 of 72 on UTM. No region is an exception. The limits of this test are its angles, one published model, and our own interpolation to the Equi7 grid.

\begin{table}[pos=!t]
\centering
\caption{Independent scenes: places at which TerraMind gives the right sign, of all places. Grid: continental grid of Equi7 (NA North America, EU Europe, AS Asia). Pass: the pass that is lit from the upper half of the image on Equi7, with the angle of its light above the horizontal line. Every place of this pass comes from another overpass. Other pass: on Equi7 only where its light lies 15\dg{} to 60\dg{} below the line. Mirror: the repair of Section~\ref{sec:fix}, on the images of the first column of results.}
\label{tab:fresh}
\scriptsize
\setlength{\tabcolsep}{2pt}
\renewcommand{\arraystretch}{1.15}
\resizebox{\columnwidth}{!}{%
\begin{tabular}{@{}lllcccccc@{}}
\toprule
 & & & Light & \multicolumn{2}{c}{Equi7} & \multicolumn{2}{c}{UTM} & Equi7 \\
\cmidrule(lr){5-6}\cmidrule(lr){7-8}
Region & Grid & Pass & above (\dg) &
\makecell{this\\pass} &
\makecell{other\\pass} &
\makecell{this\\pass} &
\makecell{other\\pass} &
mirror \\
\midrule
Brooks Range & NA & asc. & 30--38 & 0/6 & 4/4 & 5/6 & 5/6 & 6/6 \\
Alaska Peninsula & NA & asc. & 37--45 & 0/6 & 1/1 & 6/6 & 6/6 & 6/6 \\
Hawaii & NA & asc. & 25--29 & 0/6 & 6/6 & 6/6 & 6/6 & 6/6 \\
Azores & EU & asc. & 26--29 & 0/6 & 6/6 & 6/6 & 6/6 & 6/6 \\
West of Ireland & EU & asc. & 15--18 & 0/6 & 6/6 & 6/6 & 6/6 & 6/6 \\
Zagros & AS & asc. & 19--24 & 0/6 & 6/6 & 6/6 & 6/6 & 6/6 \\
Alborz & AS & asc. & 18--21 & 0/6 & 6/6 & 6/6 & 6/6 & 6/6 \\
Kolyma & AS & desc. & 33--41 & 0/6 & 5/5 & 6/6 & 6/6 & 6/6 \\
Verkhoyansk & AS & desc. & 24--27 & 0/6 & 6/6 & 6/6 & 5/6 & 6/6 \\
Sakhalin & AS & desc. & 27--29 & 0/6 & 6/6 & 6/6 & 6/6 & 6/6 \\
Sikhote-Alin & AS & desc. & 22--25 & 0/6 & 6/6 & 6/6 & 6/6 & 6/6 \\
Honshu & AS & desc. & 20--23 & 0/6 & 6/6 & 6/6 & 6/6 & 6/6 \\
\midrule
All & & & 15--45 & 0/72 & 64/64 & 71/72 & 70/72 & 72/72 \\
\bottomrule
\end{tabular}%
}
\end{table}

\emph{Three regions, many places.} This test was specified twice (Section~S6): in the first version a gate on the direction of the light failed, and the gate of the second was chosen with its values known, so passing it is no independent evidence. The answers for Iceland had been opened before the second run. Only Yukon and Kamchatka count as unseen; we therefore demanded that the result hold for these two alone, and it does.

\begin{figure*}[pos=!t]
\centering
\includegraphics[width=.8\textwidth]{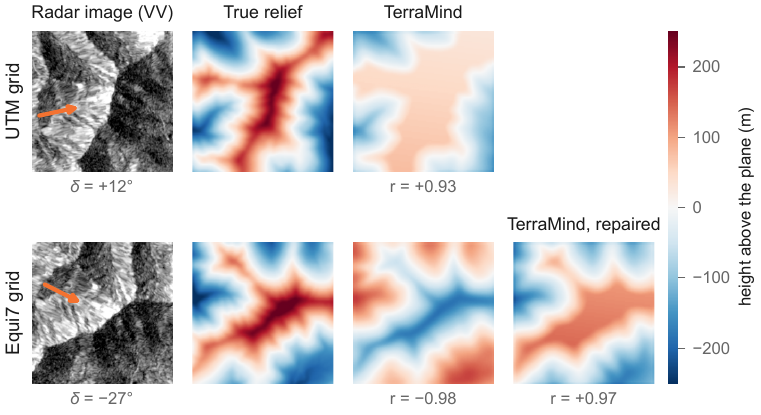}
\caption{The same scene on two map grids. One place in Yukon, ascending pass. Of the 48 places it is the one whose three correlations are closest to the medians. The arrow shows the direction in which the radar illuminates the ground. On the Equi7 grid TerraMind draws the ridge as a valley; with the repair the ridge is back.}
\label{fig:place}
\end{figure*}

In each region the one combination of pass and grid that the geometry predicts to fail does fail: 0 of 48 places are right in Yukon, ascending, 0 of 48 in Iceland, ascending, and 0 of 48 in Kamchatka, descending (Fig.~\ref{fig:place}, Table~S6). The other nine combinations are right at 95.8 to 100.0\% of the places; one of them, Kamchatka, ascending, on Equi7, lies more than 60\dg{} below the line, outside the range of the rule. The median error of the height grows from 25--57\,m on UTM to 119--142\,m on Equi7 for the same scenes; an answer without any relief would have 71--89\,m (counted afterwards), so the inverted heights are worse than none. Where the sign is right the heights are too flat, with 0.32 to 0.77 of the true size (counted afterwards as well). Three scenes hold 123 of the 144 places of the three combinations (Table~S23); counted afterwards without them, 0 of the remaining 21 are right.

\subsection{A repair without training}
\label{sec:fix}

With the rule of Section~\ref{sec:repair}, all 72 places on the independent scenes are right, and the median error falls from 106 to 15\,m, as on UTM (Table~S30). In the three regions 144 of 144 places are right instead of 0, and 285 of 288 on the whole Equi7 grid instead of 141. The mirror repairs the sign. There the relief stays somewhat too flat, with 0.70 to 0.83 of its true size (counted afterwards). Light further from the line is no general help: in the turned images, looked at afterwards (Section~S6), moving it from 15\dg{} to 30\dg{} below the line changes the error by $-$0.8\,m (interval $-$2.2 to $+$0.4\,m), and moving it to 45\dg{} makes it larger by 2.5\,m (1.0 to 4.0\,m).

\emph{Changing the sign of the answer.} Changing the sign of the answer instead of mirroring the image was compared afterwards on the independent scenes (Section~S16). It gives the right sign at 71 of the 72 places, with a median error of 20\,m against 15\,m for the mirror. The mirror has the smaller error at 55 places and the larger one at 17; the median difference is 3.0\,m (interval 1.7 to 5.9\,m). In the Zagros the change of sign was better, with 17.5 against 28.2\,m. A change of sign needs no second run of the model.

\emph{Back to a north-up grid.} The Equi7 image can also be moved back to the UTM grid before the model reads it. We tested this in the three regions in an added test, with a rule fixed before the run. All six combinations of region and pass are labelled right, with 91.7 to 100.0\% of the places (Table~S8). The second interpolation costs something: compared with the same scenes interpolated once, straight to UTM, the share is lower in four of the six and higher in none, and four answers are flat. In the combinations that fail in Yukon and Iceland the median error is 41 and 63\,m, against 24 and 26\,m after the mirror; in Kamchatka it is 25\,m both ways.

\emph{What does not help.} Averaging the answers for several mirrored versions of an image is common. Here the answers cancel: the average over O, E, N and R keeps 0.01 of the relief with its sign, against 0.86 for one untouched image (Section~S5). A map of 0.11 of the true size without a preferred sign is left (counted afterwards; 0.89 for one image).

\begin{table*}[pos=!t]
\centering
\caption{Training images and the side of the light. Should invert: the images that such a network should read upside down if the side of the light in training decides. Results: images or places with the right sign (\%), with the light from the lower and from the upper half; test images: ranges over two orientations and two passes; independent scenes: those of Table~\ref{tab:fresh}, details in Table~S25, for the lower half the range of the three sets. Size: median over the images, averaged over four orientations and two passes. $^{*}$Added after earlier results were known (Table~S13). Mean of the height maps of three networks, 40 epochs, or 160 where $4\times$ is said. $^{n}$No relief found in three of the four sets, so these shares say little.}
\label{tab:cause}
\footnotesize
\setlength{\tabcolsep}{2.2pt}
\begin{tabular}{lllccccc}
\toprule
 & Light in & Should & \multicolumn{3}{c}{Test images} & \multicolumn{2}{c}{Independent scenes} \\
\cmidrule(lr){4-6}\cmidrule(lr){7-8}
Training images & training & invert & lower & upper & Size & lower & upper \\
\midrule
\multicolumn{8}{l}{\emph{U-Net from zero}} \\
as they are & lower & upper & 97.3--100.0 & 0.4--5.4 & 0.93 & 97.2--100.0 & 0.0 \\
as they are, $4\times^{*}$ & lower & upper & 98.2--100.0 & 5.8--10.3 & 0.89 & 97.2--100.0 & 1.4 \\
east--west mirror & lower & upper & 99.1--100.0 & 0.9--2.7 & 0.95 & 100.0 & 0.0 \\
lower half only$^{*}$ & lower & upper & 99.6--100.0 & 0.4--1.8 & 0.95 & 98.6--100.0 & 0.0 \\
mirrored N--S$^{*}$ & upper & lower & 1.3--5.4 & 96.9--100.0 & 0.93 & 0.0--9.7 & 100.0 \\
all mirrors, turns & both & none & 71.9--79.0 & 70.5--76.3 & 0.31 & 76.4--84.7$^{n}$ & 79.2$^{n}$ \\
all mirrors, turns, $4\times^{*}$ & both & none & 91.1--96.0 & 92.4--96.0 & 0.84 & 85.9--91.7 & 90.3 \\
all, with direction & both & none & 99.6--100.0 & 99.6--100.0 & 0.96 & 100.0 & 100.0 \\
as they are, with dir.$^{*}$ & lower & upper & 100.0 & 99.6--100.0 & 0.96 & 100.0 & 100.0 \\
\multicolumn{8}{l}{\emph{Head on Copernicus-FM}} \\
as they are & lower & upper & 99.6--100.0 & 3.1--10.3 & 0.89 & 100.0 & 0.0 \\
all mirrors, turns & both & none & 89.3--98.2 & 89.3--97.3 & 0.73 & 96.9--98.6 & 84.7 \\
all, with direction$^{*}$ & both & none & 100.0 & 100.0 & 0.94 & 100.0 & 100.0 \\
\multicolumn{8}{l}{\emph{Head on SSL4EO-S12}} \\
as they are$^{*}$ & lower & upper & 99.1--100.0 & 2.7--7.6 & 0.90 & 100.0 & 1.4 \\
all mirrors, turns$^{*}$ & both & none & 84.4--92.0 & 85.3--89.3 & 0.67 & 88.9--92.2 & 72.2 \\
\bottomrule
\end{tabular}
\end{table*}

\subsection{The cause: in training, the light always comes from the lower half}
\label{sec:cause}

\begin{figure*}[pos=!t]
\centering
\includegraphics[width=.8\textwidth]{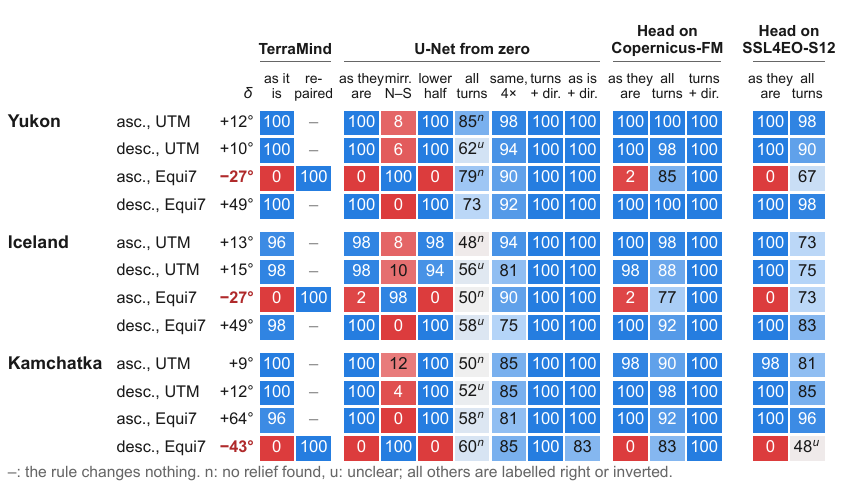}
\caption{Sign of the relief on two map grids. Places with the right sign (\%), 48 per row, for TerraMind and for the networks trained by us (mean of the height maps of three seeds). Mirr.\ N--S: all training images mirrored north--south. Lower half: mirrors and turns that keep the light in the lower half. All turns: all mirrors and turns. Same, $4\times$: four times the training steps. + dir.: with the direction of the radar as an input, after training with all mirrors and turns or with images as they are. The head on SSL4EO-S12 was not trained with the direction as an input. $\delta$: angle of the light below the horizontal line (median); red: the light comes from the upper half of the image.}
\label{fig:grid}
\end{figure*}

A published model can show the error but not its cause. We therefore trained networks that differ only in what was done to the training images. Table~\ref{tab:cause} gives the side of the light in the training images, what we expect from it, and what was found; Table~S14 and Fig.~\ref{fig:grid} have the details.

\emph{Light from the lower half only.} Trained on images as they are, the U-Net and the heads on both frozen encoders make the error of TerraMind, on mirrored images and in the same three combinations on the two grids. The error is therefore not special to TerraMind or to the way in which it generates heights. East--west mirrors do not help, as expected, and neither does a training of four times the length (a control added later): the share of images read right with the light from the upper half then rises from 0.4--5.4\% to 5.8--10.3\%. On all 936 test images, flatter ones included and counted afterwards, such shares are higher, up to 24.6\% for the heads and 16.5 to 23.0\% for the U-Net trained four times as long, and all are still labelled inverted (Table~S22).

\emph{Two controls.} The first turns the side of the light around and keeps the variety of the images: trained on images that are all mirrored north--south, the U-Net fails the other way round. The second does the reverse: every training image is mirrored and turned at random, so terrain, drainage and grain lie in many directions, but only in the four of the eight ways in which the light stays in the lower half. This U-Net inverts like the one trained on images as they are (Table~S19). For our U-Net it is therefore neither the variety of the images nor the changing orientation of the terrain that removes the inversion, but training images with the light from the upper half. The side of the light in the training images determines the direction of its bias. What the controls cannot offer is terrain that lies upside down with the light still below, because for a single image that is impossible.

\emph{Light from both halves.} Trained with all mirrors and turns, no network is labelled inverted any more, in no orientation and in no combination on the grids. This does not mean that every answer is right. The head on SSL4EO-S12 is at chance in Kamchatka, descending, on the Equi7 grid (47.9\%). After 40 epochs the U-Net has lost most of its skill: 70.5 to 79.0\% of the test images are right, with 0.31 of the true size, and on the two grids only one of its twelve combinations is labelled right, four are unclear, and in seven no relief is found (Table~S17). On the independent scenes we had predicted that it is right in all four sets; this failed, with no relief found in three of them. Trained four times as long it reads the relief again (91.1 to 96.0\% of the images, 75.0 to 97.9\% of the places on the two grids), so the loss is mostly one of training time.

For TerraMind, whose training we cannot repeat, the same cause is the simplest explanation of the same behaviour. What is published about its training agrees with it: the paper names random horizontal flips for the tokenizers and no vertical flips or turns at any stage \citep{terramind}; the code of the pretraining is not public.

\subsection{The direction of the radar as an input}
\label{sec:direction}

When the networks are trained with all mirrors and turns and are also told where the radar stands, both the U-Net and the head on Copernicus-FM read every orientation: at least 99.6\% of the test images are right, and every place in both tests on the grids. Most angles of the Equi7 grid did not occur in training: of the 72 independent places lit from the upper half, 26 have light within 5\dg{} of a training angle, nine of them within 0.4\dg. Told the opposite direction, both turn every test image and every place on the two grids upside down, so the direction is really used. The head on Copernicus-FM with the direction was added when the results of the U-Net were known.

Without mirrors and turns the direction is nearly enough. In a control added later, the U-Net was trained on images as they are, with the direction as the only addition. Contrary to our prediction, by the rule of the test, which looks at the mean of three networks, the direction alone is enough. Counted afterwards, one of the three networks alone still inverts Kamchatka, descending, on Equi7 (12.5\% right), which the mean had hidden. We therefore trained seven more networks with a rule for single networks, fixed before the training. All seven are labelled right in every case. In all, nine of ten networks are labelled right in all 19 cases and one inverts one combination, in which the relief of others is weak too: the median $r$ goes down to 0.35, and six of the ten answer with less than half of the true size (Table~S24). With whole scenes as the unit, counted afterwards, the mean of the first three networks and two of the ten alone are unclear there. Far from the light of the training the input no longer decides: told the opposite direction, the mean of the first three networks stays right in Kamchatka, ascending, on Equi7, and inverts everything else (Section~S12).

\subsection{Does the image itself hold a cue to the sign of the relief?}
\label{sec:cue}

Networks trained with all mirrors and turns mostly find the right sign without being told the direction. The encoder of Copernicus-FM may bring this from its pretraining, in which it saw a height model. We therefore specified two further tests, with these results known, for networks that never met heights before our training: the U-Net with four times the steps and the head on SSL4EO-S12. The cue counts as shown if all orientations are right, with a median $r$ of at least 0.5, and at least 10 of the 12 combinations on the two grids. By this rule it is shown in both, with 12 and 11 combinations (Section~S13). On the two grids the margin depends on the unit of counting. The intervals treat blocks of places as independent; counted afterwards with whole scenes as the unit, 10 and 10 combinations are left, just the number that was needed. On the independent scenes, with overpasses as the unit, all four sets are labelled right for both networks (85.9 to 91.7\% and 72.2 to 92.2\% of the places). This last count was corrected after the first output had been read: because of an error of units in the program, nearly all trained networks had been labelled as taking no side, and the cue did not hold. The correction changed these labels only, and no share, interval or $r$ (Section~S2).

The image, as delivered after terrain correction, therefore holds a cue that settles the sign of the relief, and a network can find it without any pretraining on heights. We do not know what this cue is. It may show where the radar stands: slopes that face the radar are foreshortened or folded over, slopes that face away can lie in shadow, and terrain correction, which uses a height model, stretches the texture of the foreshortened slopes. Or it may be the shape of the terrain itself, such as branching valleys. It is less reliable than the direction of the radar: without the direction every network was wrong at some places on the two grids.

\subsection{Tests that gave no claim, and the error in a user's units}
\label{sec:failed}

\emph{A published Equi7 product.} Sentinel-1 images are published on the Equi7 grid as single passes, but with 20\,m pixels. TerraMind cannot read such images: on tuning images averaged to 20\,m it was right in 72.5\%, and 90\% were needed (mirrored north--south 45.0\%, so there is hardly any relief to invert). We then trained the U-Net at 20\,m and read nine sets of published images from five regions. By its own rule this test is not testable, because one of its four controls was right at only 62.2\% of the places and is labelled unclear. The network is also weak at this pixel size: on our own mirrored images with the light from the upper half it is labelled unclear and not inverted (34.4 to 41.1\% right). We therefore make no claim about published products (Section~S14).

\emph{Rivers on ridges.} In other units, and looked at after the results were known, the inversion means that 66 to 87\% of the river cells in the three failing combinations are drawn above the ground around them, against 12 to 28\% for the same scenes on UTM and 9 to 22\% after the repair. An earlier plan had asked for at least 75\%, which Iceland misses, and a second quantity misses this everywhere (Section~S15).

\section{Discussion}
\label{sec:discussion}

\subsection{What the networks have learned}

That a network trained under one light can fail under the opposite light is a known kind of shortcut, and that biased light in training can shift the answers of a network has been shown on synthetic images \citep{han2024}. What we add is that a published generative model does it, that no one has to turn an image for it because a standard map grid does, that geometry tells beforehand which images are concerned, that reversing the side of the light in training reverses the error of a U-Net, and that a mirror was enough to repair it wherever we tried.

We read the results as follows. In a north-up image of Sentinel-1 the pattern of bright and dark leaves two positions for the radar, and the lower one is always the true one. The networks have found this rule. It is the kind of assumption that people make as well, with the opposite sign: people expect light from above, the networks from below. As long as the rule holds for every training image, nothing in the training asks for another cue, and tests on north-up images cannot show it, however large they are. East--west mirrors, the only mirrors that agree with the physics of the sensor, cannot show it either. This is our interpretation; we have not looked inside a network, and two results of Section~\ref{sec:angle} show that it is not the whole story for TerraMind: the test with several dates, and the difference between the two sides when the light lies near the horizontal line.

The published accuracy of TerraMind's heights does not contradict our results. Its authors describe the generated heights as structurally strong but noisy, with a mean absolute error of 163\,m for heights from Sentinel-1 GRD images \citep{terramind}, on images like those of its training. Our errors leave out the level and the plane of the heights and cannot be compared with this number.

\subsection{Where it can happen}
\label{sec:where}

\begin{figure}[pos=!t]
\centering
\includegraphics[width=\linewidth]{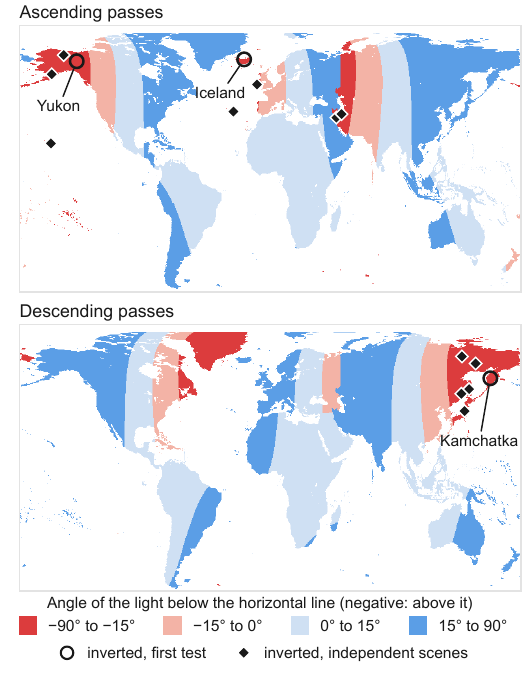}
\caption{Where the light of Sentinel-1 comes from the upper half of an image on the Equi7 grid (red), computed from the geometry of orbit and grid. The jumps are the borders between the continental grids. Circles: the three regions of the first test on the two grids; diamonds: the twelve regions of the independent scenes, each on the map of the pass in which it was inverted. The maps end at 58\dg{} south, the shares in the text at 80\dg{}.}
\label{fig:where}
\end{figure}

The geometry says where the light comes from the upper half, without any image. On the Equi7 grid (Fig.~\ref{fig:where}) at least one of the two passes of Sentinel-1 lights the image from 15\dg{} or more above the horizontal line on 14\% of the land between 80\dg{} south and 80\dg{} north, and from 15\dg{} to 60\dg{} above it, the range of our claim for turned images, on 12\%. On the grid itself we tested light 15\dg{} to 45\dg{} above the line. Counting every angle above the line, the share is 34\%, but close to the line the rule is weaker (Section~\ref{sec:angle}) and we tested no scenes on this grid there. The polar grids turn further: on EPSG 3413, north of 60\dg, a pass lies 15\dg{} or more above the line on 84\% of the land, on EPSG 3031, south of 60\dg, on 69\%. We ran no test on a polar grid (Table~S1). On UTM, between 60\dg{} south and north, it never happens. These numbers count only land that both passes can reach (Table~S5), and they describe geometry and not acquisitions.

The error concerns anyone who gives an image on such a grid, or a mirrored or turned one, to a network that estimates relief. We expect it to matter less for averages of several passes and for images in which the effect of the terrain on brightness has been removed \citep{small2011}; we have tested neither. Heights from one radar image are wanted where no good height model exists or where the ground has changed, and there a wrong sign would not be noticed by comparison. We know of no existing service that is affected; the global flood monitoring service works on the Equi7 grid \citep{wagner2026}, but it does not estimate heights from radar images.

NISAR, whose calibrated L-band data have been public since July 2026, looks to the left of its track.\footnote{NISAR user guide of the Alaska Satellite Facility, \url{https://nisar-docs.asf.alaska.edu}, and \url{https://science.nasa.gov/mission/nisar}, read on 23 December 2026; notice of the release, \url{https://asf.alaska.edu/notices/nisar-l-band-data-now-publicly-available/}, read on 25 December 2026.} By our formula the light of both of its passes then comes from the \emph{upper} half of every north-up UTM image between 60\dg{} south and 60\dg{} north, 6 to 32\dg{} above the line for the middle of the swath. A network that has learned its rule from Sentinel-1 is expected to be wrong on such images as they are published. We have not tested this. NISAR also differs in wavelength, polarisation and pixel size, so a network trained on Sentinel-1 may read no relief from it.

\subsection{Recommendations}

\begin{enumerate}
\item Before an image goes into a network that estimates relief, compute from the orbit and the map grid where the radar stands in it (Section~S4).
\item If the network was trained on north-up images of Sentinel-1 and the light comes clearly from the upper half, mirror the image north--south and the answer back. We tested this for light 15\dg{} to 45\dg{} above the line. Closer to the line we did not test the mirror on a map grid. In exact mirrors of north-up images the relief was inverted with the light 7 to 19\dg{} above the line as well (Section~\ref{sec:mirrors}); in turned images with the light 5\dg{} or less above it, the result was mixed (Table~S10). If only the predicted heights are available and the light is known to come from the upper half of the image, the sign of the relief can be changed after its plane is removed. On the independent scenes this gave the right sign at 71 of 72 places, with a median error of 20\,m against 15\,m after mirroring (compared afterwards).
\item Bringing the image back to a north-up grid restores the light of the training at any angle. It gave the right sign at 91.7 to 100.0\% of the places, but interpolating again removes fine detail that the model reads.
\item When a new network is trained, give it the direction of the radar and use all mirrors and turns, also those that put the light into the upper half. In our tests this was right at every place. The direction without mirrors and turns was enough, by our rule, for nine of ten networks, but some of them gave weak relief in one combination. Mirrors and turns without the direction left every network wrong at some places, and our U-Net then needed a longer training to read the relief at all well.
\item Report results on mirrored images beside the usual ones; they show whether a network assumes a position of the radar. Do not average answers over north--south mirrors: for TerraMind the answers cancelled.
\end{enumerate}

\subsection{Limits}
\label{sec:limits}

\emph{One satellite, one published model.} All images come from Sentinel-1, and we tested one released network that draws heights from them. The other that we know of, COP-GEN \citep{copgen}, takes images whose terrain brightness has been corrected, which removes most of what we study. The other networks were trained by us: a U-Net, and small heads on two published encoders that were kept fixed.

\emph{Scenes and angles.} The independent scenes come from 72 overpasses, but they are few per region and from one summer, and their light lies no more than about 45\dg{} above the line. The 144 places of the three regions come from only 17 scenes (Table~S23); there the intervals treat blocks of neighbouring places as independent and are too narrow if whole scenes behave alike. Within 15\dg{} of the line our evidence is that of exact mirrors of north-up images, whose light lies 7 to 19\dg{} from it, and beyond 60\dg{} we make no statement. The ground has at least 100\,m of relief unless we say otherwise (turned images: 80\,m).

\emph{Our own resampling.} We moved the scenes to the Equi7 grid ourselves; the error could not be tested on a published Equi7 product (Section~\ref{sec:failed}).

\emph{Networks.} No network with the direction as an input was trained for the longer time, so direction after 40 epochs is compared with turns after 160. This is to the disadvantage of the direction, which was still better. We did not train beyond these lengths, so it is open how far a longer training would close the gap. The controls were run with the U-Net only. Copernicus-FM and SSL4EO-S12 are not height models; what inverts are our heads on them.

\emph{Heights in the images.} The terrain correction of the images uses a height model, and stretched texture is one of its traces. A network could read this processing instead of the radar signal, and then it would fail where the ground has changed since. We tested no images without this correction, so what we say about the cue holds for terrain-corrected images only. The inversion occurs with both height models used for the correction: in the nine of the twelve regions where it is SRTM, 0 of 54 places are right, and in the three where it is ASTER, 0 of 18. Whether the networks use traces of the correction remains open. The true heights come from the height model that TerraMind was trained on, so our errors in metres are no independent measure of accuracy.

\emph{Known test places.} Many test images and places were used in more than one test. The twelve regions, and the answers of TerraMind for Yukon and Kamchatka, were new when their rules were specified.

\section{Conclusions}
\label{sec:conclusions}

The networks that we tested, trained on north-up images without the direction of the radar, behave as if the light came from the lower half of the image. TerraMind draws mountains as valleys when the radar stands in the upper half, 15\dg{} to 60\dg{} above the horizontal line or at the mirrored natural angles; closer to the line something weaker also plays a part. The direction of the radar in the image, known from orbit and map grid, predicts where: on the Equi7 grid none of 72 places in twelve regions, each seen from another overpass and lit from 15\dg{} to 45\dg{} above the line, was right, and none of 144 places in three further regions. The same direction is enough to repair this without training, by mirroring the image before the model and the answer after it. Three networks trained by us make the same error when they see north-up images only. A U-Net that saw only images lit from the upper half made the opposite error, and one that saw mirrored and turned images with the light always in the lower half made the same error as before. So the side of the light in training determines the direction of the bias of this U-Net. With all mirrors and turns the error is no longer systematic, but the U-Net needed four times the training to read the relief well, from a cue in the image that we cannot name. Given the direction of the radar as well, networks were right on nearly every image and at every place after the usual training. Without mirrors and turns it was enough, by our rule, for nine of ten U-Nets, though some gave weak relief; one still inverted one pass in one region.

The direction of the radar is known for every scene and costs two numbers. We suggest that models for radar images take it as an input, train on mirrored and turned images, and are tested on such images too.

\printcredits

\section*{Declaration of competing interest}
The authors declare that they have no known competing financial interests or personal relationships that could have appeared to influence the work
reported in this paper.

\section*{Funding}
This work was supported by the Italian Space Agency [project
``An Open, Efficient, and Customizable Pipeline for the Automated
Processing of Remote Sensed Data for Computational Agroecology''];
and Regione del Veneto, PR FESR 2021--2027, Action 1.1.1
[project ``Vitivolution: Lo Sviluppo di Soluzioni Innovative per
l'Evoluzione del Sistema Vitivinicolo Veneto'',
grant number 24279\_001703\_\allowbreak 04499230235].
The funders had no role in the study.

\section*{Data availability}
{\sloppy Sentinel-1 and Copernicus DEM data are free and open; the publishers of TerraMesh, TerraMind, Copernicus-FM and SSL4EO-S12 offer them for download. Our code, the result files, and the rules, changes and outcomes of all tests, including those that failed or gave no verdict (\texttt{ANALYSIS\_PLAN.md}), are available at \url{https://github.com/mehran-tarif/radar-relief-inversion} and archived at Zenodo (\url{https://doi.org/10.5281/zenodo.25693470}).\par}

\section*{Supplementary material}
The supplementary material follows the references. It gives all tests with rules, changes and outcomes, the formula for the direction of the light, details and full tables.

\section*{Declaration of generative AI and AI-assisted technologies in the manuscript preparation process}
During the preparation of this work, the authors used Claude (Anthropic) in order to assist with
drafting and editing the manuscript text. After using this tool, the authors reviewed and edited the
content as needed and take full responsibility for the content of the published article.

\bibliographystyle{cas-model2-names}
\bibliography{references}

\clearpage
\onecolumn
\emergencystretch=2em
\setcounter{section}{0}
\renewcommand{\thesection}{S\arabic{section}}
\renewcommand{\theHsection}{S\arabic{section}}
\setcounter{table}{0}
\renewcommand{\thetable}{S\arabic{table}}
\renewcommand{\theHtable}{S\arabic{table}}
\setcounter{figure}{0}
\renewcommand{\thefigure}{S\arabic{figure}}
\renewcommand{\theHfigure}{S\arabic{figure}}
\setcounter{equation}{0}
\renewcommand{\theHequation}{S\arabic{equation}}
\begin{center}{\Large\bfseries Supplementary material}\end{center}

\section{All tests and their outcomes}

Every test on images had its images, scores, gates and outcome rules specified in a project log before its test images were scored (Section~3.7 of the main text). Table~\ref{tab:log} lists all of them, including those that gave no result and parts that were specified but not run. The tests are called T0 to T10 here, so that they are not mixed up with the sections and tables of this supplement; in the released files the same tests are called S0 to S10 (T2b3 is S2b3, and so on). Section~\ref{sec:rulelist} gives the rules of the tests that were run, and Table~\ref{tab:guesses} what we had predicted. The rules of T0, T2b and the two encoders that were not run are in \texttt{ANALYSIS\_PLAN.md}.

\begin{table}[pos=!ht]
\centering\scriptsize
\caption{Tests and outcomes.}
\label{tab:log}
\begin{tabular}{>{\raggedright\arraybackslash}p{2.4cm}>{\raggedright\arraybackslash}p{5.8cm}>{\raggedright\arraybackslash}p{7.0cm}}
\toprule
Test & Question & Outcome \\
\midrule
T0 & Depth networks for photographs on simulated radar images & \textbf{Specified, not run}: replaced by the direct test on TerraMind (T1). No model was run \\
T1 & TerraMind on mirrored images & The sign follows the half of the image that the light comes from \\
T2a & The same on images turned to 40 directions & \textbf{No verdict}: a control failed (206 of 230 images right after a turn there and back, 207 needed). Five arms on what in the image gives the direction: no reading; the main test of three of them was not run, because their gates failed \\
T2b & The same scenes on UTM and a polar grid & \textbf{Specified, not run}: its own rule needed a verdict of T2a; replaced by T2b2 on another grid \\
T2r & T2a again with a narrower rule, a fairer control, and images from cells that no test had used & Confirmed between 15\dg{} and 60\dg{} from the horizontal line; relief is read from the fine band; a third question (several dates) gave no reading \\
T2b2 & The same scenes on UTM and Equi7 & \textbf{Not testable}: the gate on the direction of the light failed in two of three regions \\
T2b3 & T2b2 with a repaired gate & The inversion occurs in the three predicted combinations \\
T3, U-Net & Does an ordinary network trained on north-up images invert? Do turns in training decide? Is the direction enough? & It inverts on the mirrored images and in the three combinations on the grid; yes; yes \\
T3, repair & Repair of TerraMind without training & Works in all three combinations \\
T3, Copernicus-FM & The same questions for a head on a frozen encoder & The same three answers \\
T3, what is left & Do the networks with all mirrors and turns still have a cue? & True cue on the mirrored test images, by its rule, for the U-Net and for the head on Copernicus-FM; on the grids the U-Net is close to the limit and finds no relief in seven of 12 combinations \\
T3, THOR and Galileo & The same questions for two more encoders & \textbf{Specified, not run}: left out when the results of the U-Net were known \\
T4, gate & Can TerraMind read images with 20\,m pixels? & \textbf{No}: 72.5\% right, 90\% needed \\
T4b & Does a U-Net invert on a published Equi7 product? & \textbf{Not testable}: one of four controls failed; on our own mirrored images at 20\,m the network is unclear, not inverted \\
T5 & Does the image itself hold a cue that settles the sign of the relief? & Two verdicts. U-Net with four times the steps: the cue is shown, 12 of 12 combinations right. Head on SSL4EO-S12, an encoder that never saw heights: the cue is shown, 11 of 12 right. In both, 10 were needed. Control: a U-Net trained on images as they are for four times the steps inverts all the same \\
T7 & Added later: (a) all training images mirrored north--south; (b) images as they are plus the direction & (a) The network fails the other way round, on the mirrored images and on both grids. (b) By its rule the direction alone is enough: all test orientations and all 12 combinations labelled right, read from the mean of three networks. One of the three, alone, inverts Kamchatka, descending, on Equi7 \\
T6 & Would the error appear on images of NISAR? & \textbf{Not run}, no rule was fixed: a study on paper of which data exist (Section~5.2 of the main text) \\
T8 & Added later: (a) mirrors and turns that keep the light in the lower half; (b) Equi7 images brought back to UTM, read by TerraMind & (a) The side of the light decides: N and R inverted, the three combinations inverted. (b) The way back works: all six combinations labelled right \\
T9 & Added later: do the results hold on independent scenes, twelve new regions with one place per overpass in the pass lit from the upper half? & Confirmed: 0 of 72 places right with the light from the upper half, in no region an exception; the mirror works. The cue in the image holds for both networks of T5. One prediction failed: the U-Net with all mirrors and turns after 40 epochs is not right in all four sets; in three of them no relief is found \\
T10 & Added later: seven more seeds for T7 (b), each network alone & Reliable by its rule: all seven are right in all 19 cases. With the three of T7, nine of ten networks are labelled right in all 19 cases and one inverts Kamchatka, descending, on Equi7. This was not as predicted \\
\bottomrule
\end{tabular}
\end{table}

\FloatBarrier
\section{Changes made before the results of a test were known}
\label{sec:changes}

No rule was changed after a result of the same test had been seen. Additions were written down before the results concerned were seen, with two exceptions, both in T2b3: the new gate was chosen with its values known, and a further demand was added when the answers for Iceland had been opened. Some rules were changed or added after those of a test had first been fixed. The changes that matter for the conclusions are listed here, with what was known at that time; \texttt{ANALYSIS\_PLAN.md} in the released material lists all of them.
\begin{itemize}
\item \emph{T1.} Before any real image was opened: another computer, with a check that its graphics card gives the same answers as its processor; a further question (is the sign a random draw?) with its own rule and an arm with 16 decoding steps.
\item \emph{T2a.} Before any answer of the main arm had been seen: 115 instead of 120 images per pass, because fewer places met the conditions; a correction of the made-up images of one arm; and four arms that were added after the gate of that arm had failed. None of the five arms on what in the image gives the direction led to a reading.
\item \emph{T2b2.} Before any image was requested: the UTM version is moved by a random fraction of a pixel instead of half a pixel, and the order in which the verdicts are read was fixed.
\item \emph{T2b2, gate on the light.} The rule said that a failed gate stops the test before any test image. The gate failed in Yukon and Kamchatka and passed in Iceland. We applied the rule region by region, and TerraMind read the places in Iceland. This is why Iceland counts as seen before in T2b3.
\item \emph{T2b3, gate on the light.} Replaced after the first gate had failed (Section~\ref{sec:gate}). The values of the new gate were known when it was chosen. No answer of the model on the three regions had been opened. After the answers for Iceland had been opened and before the second run, the demand was added that the result must also hold without Iceland.
\item \emph{T3, direction and repair.} Two questions were added after the first version of the plan and before any code of T3 was run: whether the direction of the radar as an input is enough, and whether a mirror repairs TerraMind. For the repair it was known that TerraMind was right at none of the places in the three combinations.
\item \emph{T3, Copernicus-FM.} The network that is told the direction was added to this part when the results of the U-Net were known and before any number of this part existed.
\item \emph{T3, answers that take no side.} In a test on made-up ground, a network without any cue still leaned to one side by chance, with answers of 0.03 of the true size. Before any real image was used, the label ``no side taken'' was added for answers below 0.20, the gate was extended by this limit, and the effect of the turns is measured by the relief with its sign instead of the share of right signs. The verdicts are the same without these changes.
\item \emph{T3, second try.} A second training with more steps was allowed for a network that fails the gate. It was never needed.
\item \emph{T3, encoders.} The plan named three encoders. Only Copernicus-FM, named there as the main one, was run. The other two, THOR and Galileo, were left out when the results of the U-Net were known; nothing was computed with them.
\item \emph{T4b, box in Alaska.} Moved to the east within the same mountains, because the catalogue has no ascending scene for the first box in the summer of 2023. No image had been opened.
\item \emph{T5.} The limits of this test were set after the results of T3 were known. T5 repeats a question of T3 with other networks. Before either part was run, the two parts were given separate verdicts, and the second try at the gate was removed. The control for the length of the training was added when both verdicts were known, and its rule was fixed before any of its networks was trained.
\item \emph{T7.} Two networks that were added later. Their rules were fixed when all other results were known and before any of these networks was trained.
\item \emph{T8.} One more network and the way back to a north-up grid, added later. Their rules were fixed when all other results were known, before the network was trained and before TerraMind read a returned image.
\item \emph{T9.} The rules were fixed when all results of T1 to T8 were known. Before the first image was requested, the search for places was extended in three regions, because the program had stopped after 240 points of the raster and most points of the island regions are sea. After the first output had been read, an error of units was found in the program: the size of the answers of the trained networks was divided once too often, so that nearly all of them were labelled ``no side taken'' and the cue did not hold. The correction changed these labels only, and no share, interval or $r$. The results on TerraMind and on the mirror were not concerned.
\item \emph{T10.} The rules were fixed before those of T9, when all results of T1 to T8 were known, also the three networks of T7 alone, and before any of the new networks was trained.
\end{itemize}

The plan of T2r describes set D as other images from known cells. In fact 195 of its 199 images are test images of T1, because only the images of the first turned test with 40 directions had been excluded. The verdict of T2r rests on set F, which shares no cell with T1.

\section{The rule of each test}
\label{sec:rulelist}

Table~\ref{tab:rules} gives the outcome rules in short, Table~\ref{tab:gates} what the gates and controls gave. The labels right, inverted, unclear and no relief found are those of Section~3.6 of the main text, no side taken that of Section~3.5. The table gives the main outcomes; the rules also name others, which are all in \texttt{ANALYSIS\_PLAN.md}. A result that fits no named outcome gives no claim. ``Predicted'' means: right if the light comes from the lower half, inverted if it comes from the upper half. The three combinations are Yukon and Iceland, ascending, and Kamchatka, descending, on the Equi7 grid; Kamchatka, ascending, on Equi7 lies more than 60\dg{} from the line and enters only the rule of T5, which counts all twelve combinations.

\begin{table}[pos=!ht]
\centering\scriptsize
\caption{Gates, controls and outcome rules of the tests that were run. Every entry had to hold in both passes, except where the images of both passes were counted together: relief found in T1, the turn there and back in T2a, the gate of the networks, and T4.}
\label{tab:rules}
\begin{tabular}{>{\raggedright\arraybackslash}p{1.7cm}>{\raggedright\arraybackslash}p{5.4cm}>{\raggedright\arraybackslash}p{8.2cm}}
\toprule
Test & Gates and controls & Outcome \\
\midrule
T1 & Brightness fits the slopes in at least 70\% of the images; tokenizer keeps the sign in at least 95\%; relief found & The half decides: O and E right, N and R inverted. Other named outcomes: one side is preferred (one of O and E right, the other inverted); the light is not used (all four right) \\
T2a & A turn there and back: at least 90\% right; tokenizer at least 95\% at 12 directions & Predicted label with relief found at every direction 15\dg{} or more from the line; or only from 15\dg{} to 45\dg{}. No verdict if a control fails \\
T2r & The four mirrors with one interpolation have the labels of T1; O at least 90\% right & Confirmed: predicted label at 15, 30, 45 and 60\dg{} on both sides on set F, no opposite label on set D. Fine band: the sign follows the fine part in all mixed images, the fine part alone is right for O and inverted for N, and $|r|$ on the terrain of the fine part is at least 0.10 above that on the terrain of the coarse part. Dates: both mixtures follow the mean, or both follow the date \\
T2b2, T2b3 & Light within 5\dg{} of the computed direction; brightness fits the slopes in at least 70\%; tokenizer at least 95\% & Inversion on a real grid: all six combinations on UTM right and the five on Equi7 as predicted. T2b3 also: the same for Yukon and Kamchatka alone \\
T3, inversion & Gate of Section~3.5 of the main text for the networks trained on images as they are; brightness fits the slopes in at least 70\% & O and E right, N and R inverted; on the grids the rule of T2b3 \\
T3, turns & As above & Turns decide: N and R inverted for the network trained on images as they are; with all mirrors and turns not inverted, and the relief with its sign ($r$ times size) higher by at least 0.30, lower bound of the interval above 0.15 \\
T3, what is left & As above & True cue: O, E, N and R right with all mirrors and turns. Sign lost: every case unclear or without a side \\
T3, direction & As above; told the opposite direction, the answers must be inverted & Enough: O, E, N and R right and the eleven combinations of the grids right \\
T3, repair & Tokenizer at least 95\% on the mirrored heights & Works: the three combinations right. Fails: one still inverted \\
T4 & None & Passed if at least 90\% of 40 images are right \\
T4b & Gate of Section~3.5 of the main text at 20\,m; at least 30 places in every main and control set; brightness fits the slopes in at least 70\%; four controls right & Inversion on a published product: the three main sets inverted \\
T5 & Gate for the networks trained on images as they are (second encoder; control with four times the steps) & Cue shown: O, E, N and R right with a median $r$ of at least 0.5, and at least 10 of 12 combinations right. Control: a longer training on images as they are inverts all the same if the rules of T3, inversion, are met \\
T7 (a) & Gate on images mirrored as in the training; N and R right & Fails the other way round: O and E inverted, the three combinations right and the other eight inverted. The light is not the cause: O and E right \\
T7 (b) & Gate; O and E right & Direction alone is enough: N and R right and the eleven combinations right. Not enough: N and R inverted \\
T8 (a) & Gate; O and E right & The side of the light decides: N and R inverted and the three combinations inverted. Variety is enough: N and R right \\
T8 (b) & None & Works: all six returned combinations right. Fails: none of the three right \\
T9 & Light within 5\dg; brightness fits the slopes in at least 70\% of every set; at least 40 overpasses and six regions with three places; tokenizer at least 95\%; both sets on UTM right & Confirmed: the set lit from the upper half inverted, the other pass on Equi7 right, and in no region more than half of the places of the first set right. Mirror works: this set right after the mirror. The cue holds: all four sets right for the network \\
T10 & Gate for each network & From the seven new networks, each alone, 19 cases each (O, E, N, R in both passes and the eleven combinations). Not reliable: at least one network with a case labelled inverted. Reliable: all networks right in all cases \\
\bottomrule
\end{tabular}
\end{table}

\begin{table}[pos=!ht]
\centering\footnotesize
\caption{What the gates and controls gave. Needed: the limit in the rule. The four failures are T2a, T2b2, T4 and T4b; the failed gates and controls of the five arms of T2a are in \texttt{ANALYSIS\_PLAN.md}. Controls that Table~\ref{tab:rules} names and this table does not all held.}
\label{tab:gates}
\setlength{\tabcolsep}{5pt}
\begin{tabular}{l>{\raggedright\arraybackslash}p{6.8cm}lll}
\toprule
Test & Gate or control & Needed & Result & \\
\midrule
T1 & Brightness fits the slopes & 70\% & 99.7 and 100.0\% & passed \\
 & Tokenizer keeps the sign & 95\% & 99.5 to 99.6\% & passed \\
 & Relief found, above chance by & 0.10 & 0.79 & passed \\
T2a & A turn there and back & 90\% & 89.6\% & \textbf{failed} \\
T2r & Four mirrors, one interpolation: O, E & right; O 90\% & 94.9 to 100.0\% & passed \\
 & The same: N, R & inverted & 6.3 to 18.0\% & passed \\
 & Fine band, mixed images: $|r|$ on the terrain of the fine part above that of the coarse part & 0.10 & 0.57 or more & passed \\
T2b2 & Light within 5\dg{} (largest median): Yukon, Iceland, Kamchatka & 5\dg & 7.3, 4.6, 5.1\dg & \textbf{failed} \\
T2b3 & Light, from the incidence angle & 5\dg & 2.0\dg & passed \\
 & Turn between the two grids & 5\dg & 2.0\dg & passed \\
 & Brightness fits the slopes & 70\% & 100.0\% & passed \\
 & Tokenizer keeps the sign & 95\% & 100.0\% & passed \\
T3 & Brightness fits the slopes & 70\% & 99.4 and 99.6\% & passed \\
 & Gate: U-Net, head on Copernicus-FM & 80\% & 99.6 and 98.7\% & passed \\
 & Repair: tokenizer keeps the sign & 95\% & 100.0\% & passed \\
T4 & TerraMind on images with 20\,m pixels & 90\% & 72.5\% & \textbf{failed} \\
T4b & Gate at 20\,m & 80\% & 89.5\% & passed \\
 & Brightness fits the slopes & 70\% & 100.0\% & passed \\
 & Four controls labelled right & right & 62.2\% unclear, three right & \textbf{failed} \\
T5 & Gate: head on SSL4EO-S12; U-Net with four times the steps, as they are & 80\% & 99.6 and 99.8\% & passed \\
T7 & Gate: all mirrored; as they are with direction & 80\% & 99.6 and 100.0\% & passed \\
T8 & Gate: lower half only & 80\% & 99.8\% & passed \\
T9 & Light, from the incidence angle (largest median) & 5\dg & 3.9\dg & passed \\
 & Brightness fits the slopes & 70\% & 98.4 to 100.0\% & passed \\
 & Overpasses; regions with at least three places & 40; 6 & 72; 12 & passed \\
 & Tokenizer keeps the sign & 95\% & 100.0\% & passed \\
T10 & Gate, seven networks & 80\% & 100.0\% & passed \\
\bottomrule
\end{tabular}
\end{table}

\begin{table}[pos=!ht]
\centering\scriptsize
\caption{Our predictions: the probabilities that the log gives, written down with the rules and before the results, and what came. Not as predicted: the outcome to which we had given the largest probability did not come.}
\label{tab:guesses}
\begin{tabular}{>{\raggedright\arraybackslash}p{1.9cm}>{\raggedright\arraybackslash}p{7.6cm}>{\raggedright\arraybackslash}p{5.8cm}}
\toprule
Test & Prediction & What came \\
\midrule
T1 & All four conditions right 10 to 15\%; the rest was split without numbers & One half right, the other inverted \\
T2a, light & The rule holds at all angles 60\%, only near the natural angles 25\%, other 15\%; if at all angles, the change lies within 5\dg{} of the line 75\% & No verdict (not as predicted); without the failed control it would have been the second. Two of the four change points lie beyond 5\dg{} (not as predicted) \\
T2a, arms & Made-up images usable 60\%; the coarse part gives the direction 65\%, no reading 20\%, the fine part 10\%, not testable 5\% & Not usable (not as predicted); not testable (not as predicted) \\
T2b & All eight combinations as predicted 70\% & Not run \\
T2r & Confirmed 85\%; fine band 80\%; several dates: the sign follows the slopes 75\% & Confirmed; fine band; no reading (not as predicted) \\
T2b2, T2b3 & Inversion on the grid 70\%, in part 12\% (the same for both) & Not testable (not as predicted); then inversion \\
T3, U-Net & Gate 85\%; inverted on mirrored images 90\%, on the grids as well 65\%; turns decide 85\%; what is left: true cue 45\%, sign lost 35\%, other 20\%; direction is enough 60\%, only on mirrored images 25\%, no verdict 10\% & All as predicted; the true cue by its rule only \\
T3, repair & Works 93\% & Works \\
T3, Copernicus-FM & Gate 75\%, after a second try 90\%; inverted on mirrored images 85\%, on the grids 65\%; turns decide 80\%; what is left: sign lost 50\%, true cue 25\%; direction is enough 55\% & As predicted, except what is left: true cue (not as predicted) \\
T3, first plan & Gate and then inverted: Copernicus-FM 85\% and 85\%, THOR and Galileo 80\% and 80\% & As predicted for Copernicus-FM; the other two were not run \\
T4 & TerraMind reads images with 20\,m pixels 75\% & It does not (not as predicted) \\
T4b & Gate 90\%; the four controls hold 85\%; the three main sets inverted 80\%; right there with the direction 85\%; Alps and Norway, ascending, between 40 and 90\% right & One control failed (not as predicted), so there is no verdict; the rest came as predicted \\
T5 & U-Net with four times the steps: cue shown 15\%, not shown 45\%. Head on SSL4EO-S12: shown 50\%, not shown 20\%. Control inverts all the same 90\% & Shown (not as predicted); shown; inverts all the same \\
T7 (a) & Fails the other way round 85\% & So it does \\
T7 (b) & Direction alone is not enough 80\%, no claim 12\%, right on the mirrored images or everywhere 5\% & It is enough (not as predicted) \\
T8 (a) & The side of the light decides 80\%, no claim 8\%, only on mirrored images 5\%, not testable 5\%, variety is enough 2\% & The side of the light decides \\
T8 (b) & Works 85\%; a lower median $r$ than after the mirror in all three combinations 80\% & Works; not lower in Kamchatka, 0.972 against 0.967 (not as predicted) \\
T9 & Confirmed 70\%, with exceptions 10\%, not testable 15\%; mirror works 85\%; cue holds: U-Net 75\%, head on SSL4EO-S12 65\%; right everywhere: direction with mirrors and turns 90\%, without 70\% & All as predicted; that all other networks with all mirrors and turns are right everywhere, a prediction without a number, failed for the U-Net after 40 epochs (not as predicted) \\
T10 & Not reliable 80\%, no claim 12\%, reliable 8\% & Reliable (not as predicted) \\
T6 & Images of NISAR usable as a test: TerraMind 35\%, U-Net 45\%; if so, inverted 90\% & Not run \\
\bottomrule
\end{tabular}
\end{table}

\FloatBarrier
\section{Where the radar stands in the image}
\label{sec:formula}

Let $\varphi$ be the latitude of the place, $d$ its distance from the track divided by the radius of the Earth (angle), $i$ the inclination of the orbit (Sentinel-1: 98.18\dg), and $q$ the fraction of a turn that the Earth makes during one orbit (12 days divided by 175 orbits). Let $s$ be the latitude of the point under the satellite from which the place is seen. The azimuth of the line of
sight at this point is
\begin{equation}
\alpha=\operatorname{atan2}\!\left(\cos i-q\cos^2 s,\;\pm\sqrt{\cos^2 s-\cos^2 i}\right)\pm' 90\text{\dg},
\end{equation}
with $+$ under the root for ascending and $-$ for descending passes, and $\pm'=+$ for a radar that looks to the right and $-$ for one that looks to the left. The latitude $s$ follows by iteration from
\begin{equation}
\sin\varphi=\sin s\cos d+\cos s\sin d\cos\alpha .
\end{equation}
With the difference in longitude $\Delta\lambda=\operatorname{atan2}(\sin\alpha\sin d\cos s,\;\cos d-\sin s\sin\varphi)$, the direction from the place to the radar, clockwise from true north, is
\begin{equation}
\psi_{N}=\operatorname{atan2}\left(-\sin\Delta\lambda\cos s,\;\cos\varphi\sin s-\sin\varphi\cos s\cos\Delta\lambda\right).
\end{equation}
The angle $\psi$ in the image is found by projecting the place and a point 200\,m away in the direction $\psi_N$ to the map grid and taking the direction between them, clockwise from the upper edge of the image. The distance from the track changes the result little at low and middle latitudes: over the swath of Sentinel-1 (345 to 640\,km) the direction varies by less than 3\dg{} up to 45\dg{} of latitude, by 5\dg{} at 60\dg, 7\dg{} at 70\dg{} (9\dg{} in the south) and 16\dg{} at 80\dg.

Table~\ref{tab:where} gives the share of the land on which the light comes from the upper half, for map grids in use. For Sentinel-1 a distance of 475\,km from the track is used. Where the distance of an image is not known, the paper uses 500\,km; up to 70\dg{} of latitude the two differ by less than 1\dg{} in the direction of the light. For NISAR we used an inclination of 98.4\dg, 173 orbits in 12 days, and the middle of the swath (650\,km). On the European grid EPSG 3035 one pass lies above the line on 57\% of the land, but mostly by a small angle. On north-up images between 60\dg{} south and north the light reaches 26\dg{} below the line. Many areas are imaged regularly in one pass only.

\begin{table}[pos=h!]
\centering\footnotesize
\setlength{\tabcolsep}{3.2pt}
\caption{Share of the land (\%, by area, cells of 0.25\dg, up to 80\dg{} of latitude) by the position of the light. Above: upper half of the image; 15+: at least 15\dg{} above the horizontal line; near: within 15\dg{} of it. One of the two: at least one pass. Last two columns: the same for ground with relief (standard deviation of heights of at least 60\,m within about 9\,km). Cells that a satellite never sees are left out: with the distances from the track used here, Sentinel-1 sees nothing south of about 77.4\dg{} S and NISAR nothing north of about 75.6\dg{} N. So the shares count 303{,}323 of 315{,}436 land cells for Sentinel-1 on Equi7, 35{,}201 of 47{,}314 on EPSG 3031, and 59{,}021 of 67{,}225 for NISAR on EPSG 3413 (99, 81 and 93\% of the area), and all cells in the other rows. Of all land up to 80\dg{}, at least one pass lies above the line on 34, 63 and 67\% in these three rows. UTM: between 60\dg{} south and north. Geometry only.}
\label{tab:where}
\begin{tabular}{l*{11}{r}}
\toprule
 & \multicolumn{3}{c}{Ascending} & \multicolumn{3}{c}{Descending} & \multicolumn{3}{c}{One of the two} & \multicolumn{2}{c}{With relief} \\
\cmidrule(lr){2-4}\cmidrule(lr){5-7}\cmidrule(lr){8-10}\cmidrule(lr){11-12}
Satellite, grid & above & 15+ & near & above & 15+ & near & above & 15+ & 15--60 & above & 15+ \\
\midrule
Sentinel-1, UTM (60\dg{} S to 60\dg{} N) & 0 & 0 & 94 & 0 & 0 & 94 & 0 & 0 & 0 & 0 & 0 \\
Sentinel-1, Equi7 & 18 & 7 & 61 & 17 & 7 & 57 & 34 & 14 & 12 & 37 & 17 \\
Sentinel-1, EPSG 3035, Europe & 9 & 0 & 36 & 48 & 7 & 76 & 57 & 7 & 7 & 47 & 4 \\
Sentinel-1, EPSG 3413, north of 60\dg & 51 & 43 & 19 & 49 & 41 & 17 & 91 & 84 & 51 & 88 & 77 \\
Sentinel-1, EPSG 3031, south of 60\dg & 62 & 54 & 16 & 33 & 25 & 16 & 77 & 69 & 44 & 78 & 69 \\
NISAR, UTM (60\dg{} S to 60\dg{} N) & 100 & 49 & 51 & 100 & 49 & 51 & 100 & 53 & 53 & 100 & 56 \\
NISAR, EPSG 3413, north of 60\dg & 44 & 34 & 20 & 45 & 42 & 8 & 72 & 64 & 38 & 72 & 64 \\
NISAR, EPSG 3031, south of 60\dg & 32 & 26 & 10 & 75 & 66 & 12 & 100 & 92 & 51 & 99 & 90 \\
\bottomrule
\end{tabular}
\end{table}

\section{Details of images and training}

\paragraph{Images} VV and VH in dB, as delivered (terrain-corrected position, no correction of the terrain brightness). Missing pixels (at most 0.5\%) are filled with the median of the image. Turned images are cut from the tiles of $264\times264$ pixels, so that the turned window is filled. Rows run from north to south and columns from west to east; this was checked from the coordinates of every tile. Above a mean height of about 1900\,m the tokenizer of TerraMind keeps less of the true relief (median $r$ 0.67); the sign does not change there, but the later tests with TerraMind use places up to 1800\,m only. The pass of a TerraMesh tile follows from the local solar time in the name of its scene.

\paragraph{TerraMind} One decoding step of the generator and ten steps of the image decoder, as in the model card. Among pairs of answers for the same image that both show relief, 100.0\% agree in sign in each of the four conditions (these are at least 98.4\% of all pairs). For untouched images this also holds when the tokens are drawn in 16 rounds instead of one (100 images). The tokenizer keeps the sign of the true heights in at least 99.5\% of the images in all four conditions.

\paragraph{Turned images} To move the light through the whole circle, images are turned to 24 directions (40 in a first run), 15\dg{} apart, with one bilinear interpolation. So that no corner is empty, a window of 186 pixels is cut out and enlarged to $224\times224$, which gives pixels of 8.3\,m, and the answer is scored in the disc that fits into this window at every direction. The relief inside this disc is at least 80\,m and the mean height at most 1800\,m. Because the first run on such images failed one of its controls (Section~4.2 of the main text), the result that we report comes from a second run. It is decided by 140 images from 27 cells that no earlier step had used (set F; 16 cells on ascending and 22 on descending passes). A second set of 199 images from known cells (set D) was only not allowed to disagree. It is no independent evidence, because 195 of its images had already been read, untouched, mirrored and after exact quarter turns.

For one question on these images, three dates of the same place, seen from the same track, are used (77 places on ascending and 80 on descending passes, one per cell, 83 to 192 days between neighbouring dates). They come from the same tiles.

\paragraph{Where the images come from} The mirrored and turned images are spread evenly over the seasons; the scenes on the two grids are from the summers of 2021 (independent scenes) and 2023 (three regions, 1 to 4 scenes per region and pass). The three regions were chosen from the geometry and from a public catalogue that shows whether both passes exist. Each Sentinel-1 image was read in its own UTM pixels. The UTM version is moved by a fraction of a pixel, so that both versions have been interpolated equally often. In the independent scenes the other pass on Equi7 is scored at 64 of 72 places: at the other eight (Alaska Peninsula five, Brooks Range two, Kolyma one) the light lies outside the range of 15 to 60\dg, and their answers were not scored.

\paragraph{Scores} The correlation is computed on heights averaged over $2\times2$ pixels, for the mirrored images at full resolution. With the heights of another place the median of $|r|$ is 0.19 on the mirrored images. Two 97.5\% intervals hold together with at least 95\%.

\paragraph{Averages over mirrored versions} The average over O, E, N and R was planned as a description, without a rule. The planned measure is the relief with its sign: 0.01 after the average, 0.86 for one untouched image. The size of the map, 0.11 against 0.89, was counted afterwards.

\paragraph{Further planned scores} The mirrored images were also scored by the slope from west to east alone: the same pattern (at least 99.8\% right with the light from the lower half, at most 1.7\% from the upper half). With the shares of the four conditions written as contrasts, all of the effect lies in the one between lower and upper half ($0.98$ to $1.00$ of 1); shape of the terrain, side and pass add at most 0.01.

\paragraph{Relief on the two grids} The true heights are Copernicus DEM GLO-30, read by one bilinear interpolation at the pixel centres of each version. Places were drawn from a raster of 0.05\dg{} by 0.1\dg{} in the order of a hash of their coordinates; they have a relief of at least 100\,m, a mean height of at most 1800\,m, and at most 20\% snow or ice and 20\% water. Blocks of 0.1\dg{} by 0.2\dg{} are the unit of the bootstrap.

\paragraph{Networks} Crops of 224 of 264 pixels, 40 epochs of 114 batches of 16 images, AdamW with weight decay 0.05, a learning rate of $10^{-3}$ that falls to zero along a cosine, random seeds 0, 1 and 2, last epoch used, nothing selected on test images. The target is the relief without its plane, divided by its spread, on $2\times2$ averages. In these units an answer without relief has a mean squared error of 100\%; with all mirrors and turns the U-Net leaves 92 to 97\% on the test images after 40 epochs and 34 to 44\% after 160. The U-Net has a ResNet-18 encoder (segmentation-models-pytorch 0.6.0) and 14.3
million weights. The head on Copernicus-FM takes blocks 3, 6, 9 and 12, normalises each, mixes them to 256 channels and enlarges them in three steps to $112\times112$ values; sine and cosine of the direction of the radar enter after the mixing. Position, date and area are given to the encoder as unknown. The same head, without the direction, reads the same blocks of the SSL4EO-S12 encoder (ViT-B/16, masked autoencoder, Sentinel-1, 100 epochs). Its images are scaled as in the public code of its authors (from two spreads below to two spreads above the mean, to whole numbers from 0 to 255); that this holds for the Sentinel-1 weights is assumed, because that script is not public. The longer training of the U-Net has 160 epochs of the same batches, with the cosine stretched over the whole length; so has the control on images as they are. The control with the light in the lower half only draws one of four ways for each image: untouched, the east--west mirror, the quarter turn that brings the light to the lower edge (counter-clockwise for ascending and clockwise for descending passes), and the mirror image of that turned image. For a given seed the order of the images and the crops are the same in all ways of training. The direction is given as two constant channels, to the U-Net with the image and to the frozen encoder's head only. Cells closer than 25\,km to each other always stay in the same part of the data. All TerraMind runs were made on one computer; all U-Nets at 10\,m were trained on another (an NVIDIA RTX 3060 laptop GPU) and read on the first, where the two machines agreed to 0.002 of the relief.

\paragraph{Gate and size of the answers} The gate for the networks trained on images as they are and for the three controls had three parts: at least 80\% of the tuning images right, relief found, and answers of at least 0.20 of the true size. The other networks had no gate, because reading little is one of their possible results. If only the true relief and its mirror image in height come into question, and the true one has the probability $p$, the mean that a network trained with the squared error answers with is $2p-1$ times the relief. The limit of 0.20 for the size is practical; no label would change with any limit from 0 to 0.26. The smallest size in all 754 cases (T3, T4b, T5 and T7 to T10) is 0.27, for one of the ten networks of T10 in Kamchatka, descending, on Equi7.

\section{The gate that failed (T2b2) and the one that replaced it (T2b3)}
\label{sec:gate}

The first gate read the direction of the light from the brightness and the slopes of 12 places per region and asked for a median within 5\dg{} of the computed direction. The largest medians were 7.3\dg{} in Yukon, 4.6\dg{} in Iceland and 5.1\dg{} in Kamchatka, so by its own rule the first version of the test was not testable. The rule said that a failed gate stops the test before any image is read; we applied it region by region, so TerraMind did read Iceland, where the gate had passed. A check without the model showed two reasons for the failure. The reading scatters by 11 to 16\dg{} (interquartile range) between places, so that a median of 12 places misses the limit in 21 to 51\% of all draws. And there is a real lean of 2 to 5\dg{} to the south, of unknown cause, that is present with all 60 places too. The number of places is therefore not the whole reason: with all 60 the first gate fails as well, by one value (Yukon, ascending, on Equi7: 5.2\dg). The lean never moves the light across the
horizontal line at any place. The second gate fits a plane to the incidence angle that is delivered with each scene, which contains no terrain; all medians lie within 2.0\dg{} of the computed direction, and the turn between the two grids is met within 2.0\dg.

The second gate was chosen after its values were known, so passing it is no independent evidence. It and the rules of the verdict were fixed when no answer of the model for Yukon and Kamchatka existed and the answers for Iceland from the first version had not been opened. These were opened next, before the second run, so only Yukon and Kamchatka count as unseen. Then the demand was added that the result must also hold for Yukon and Kamchatka alone, and after that the second run started. The demand is met. The rules also ask for any difference between the two runs on Iceland: the shares differ by at most 2.1 points (ascending, UTM: 97.9\% in the first and 95.8\% in the second), and no label changes.

\paragraph{Results in the three regions} In each region the one combination that the geometry predicts to fail does fail: ascending in Yukon (0 of 48 places right), ascending in Iceland (0 of 48) and descending in Kamchatka (0 of 48). The other nine combinations are right in 95.8 to
100.0\% of the places. In the three combinations, 95.8 to 100.0\% of the places have another sign on Equi7 than on UTM; in the other three it is 0.0 to 4.2\%. That the failing pass changes from region to region, as computed beforehand, excludes explanations by one of the passes. The places are not independent, because few scenes cover them; in each of the three combinations a single scene holds 39 to 44 of the 48 places. But, counted scene by scene afterwards, no place in any of their 9 scenes is right, and in every scene of the other combinations most places are. Three scenes hold 123 of the 144 places of the three combinations; without them 0 of the remaining 21 are right (21 of 21 after the repair of Section~4.4 of the main text). The tokenizer keeps the sign of the true heights at every place on both grids. The median error of the height, after removing the plane, grows from
25--57\,m on UTM to 119--142\,m on Equi7 for the same scenes. An answer without any relief would have an error of 71--89\,m there, so the inverted heights are worse than none. Also where the sign is right, the heights are too flat: they have 0.32 to 0.77 of the size of the true relief. On these scenes the median $r$ on UTM, 0.73 to 0.93, is lower than on the images from TerraMesh (0.98).

\begin{table}[pos=h!]
\centering
\caption{TerraMind on two map grids and after the repair. The same Sentinel-1 scenes, 48 places per row. Scenes: number of different Sentinel-1 scenes that cover them. Light: range of the angle below the horizontal line over the places (negative: above it). Right: places with the right sign (\%). Size: standard deviation of the heights relative to the true ones (median). Error: median over places of the root mean square error in metres after removing the plane. Flat: the same error for an answer without any relief. Size, flat and the number of scenes were counted after the test. The repair changes only the three combinations with
the light from the upper half. Intervals are in Table~\ref{tab:intervals}. For the ascending pass in Kamchatka on Equi7, more than 60\dg{} from the line, no rule was set.}
\label{tab:grid}
\footnotesize
\setlength{\tabcolsep}{4pt}
\begin{tabular}{llrcrrrrr}
\toprule
Region & Pass, grid & Scenes & Light (\dg) & Right & $r$ & Size & Error & Flat \\
\midrule
Yukon & ascending, UTM & 3 & $+$10 to $+$12 & 100.0 & 0.93 & 0.65 & 44 & 83 \\
 & descending, UTM & 1 & $+$10 to $+$11 & 100.0 & 0.88 & 0.50 & 50 & 83 \\
 & ascending, Equi7 & 3 & $-$27 to $-$23 & 0.0 & $-$0.97 & 0.75 & 142 & 85 \\
 & \quad with the repair & & & 100.0 & 0.98 & 0.75 & 24 &  \\
 & descending, Equi7 & 1 & $+$49 to $+$49 & 100.0 & 0.97 & 0.64 & 31 & 85 \\\addlinespace
Iceland & ascending, UTM & 3 & $+$13 to $+$15 & 95.8 & 0.84 & 0.45 & 57 & 85 \\
 & descending, UTM & 3 & $+$13 to $+$15 & 97.9 & 0.73 & 0.32 & 66 & 85 \\
 & ascending, Equi7 & 3 & $-$27 to $-$26 & 0.0 & $-$0.82 & 0.40 & 127 & 89 \\
 & \quad with the repair & & & 100.0 & 0.97 & 0.83 & 26 &  \\
 & descending, Equi7 & 3 & $+$48 to $+$53 & 97.9 & 0.92 & 0.54 & 50 & 89 \\\addlinespace
Kamchatka & ascending, UTM & 4 & $+$9 to $+$12 & 100.0 & 0.88 & 0.68 & 39 & 74 \\
 & descending, UTM & 3 & $+$10 to $+$12 & 100.0 & 0.92 & 0.77 & 25 & 74 \\
 & ascending, Equi7 & 4 & $+$64 to $+$67 & 95.8 & 0.93 & 0.52 & 42 & 71 \\
 & descending, Equi7 & 3 & $-$44 to $-$43 & 0.0 & $-$0.96 & 0.75 & 119 & 71 \\
 & \quad with the repair & & & 100.0 & 0.97 & 0.70 & 25 &  \\
\bottomrule
\end{tabular}
\end{table}

With the repair of Section~4.4 of the main text the median error in the three combinations falls to 24--26\,m. In Yukon and Iceland this is less than for the same scenes on UTM, in Kamchatka it is the same. On the descending passes of Yukon and Iceland, where nothing is mirrored, the answers are also better on Equi7 than on UTM; on the ascending pass of Kamchatka they are worse (Table~\ref{tab:grid}). Light further from the horizontal line is no general help either. Looking at the turned images afterwards, we found that moving the light from 15\dg{} to 30\dg{} below the line changes the error by $-$0.8\,m (interval $-$2.2 to $+$0.4\,m), and moving it to 45\dg{} makes it larger by 2.5\,m (1.0 to 4.0\,m). We leave the differences between the grids unexplained.

\clearpage
\section{Intervals}

\begin{table}[pos=h!]
\centering\footnotesize
\caption{Images or places on which TerraMind gives the right sign, with 97.5\% intervals (\%). Bootstrap: over whole cells, blocks of neighbouring places or overpasses; it has no width when all agree. Exact: binomial interval for independent images; images or places from the same cell, block or overpass may be dependent, so the exact intervals can be too narrow. The twelve regions of the independent scenes were chosen and are no random sample of the land. In none of the twelve regions is a place right on Equi7 with the light from the upper half; if they were a random sample of regions, the exact interval for 0 of 12 regions would be 0.0 to 30.6\%.}
\label{tab:intervals}
\begin{tabular}{llrll}
\toprule
Set & Right & Units & Bootstrap & Exact \\
\midrule
Mirrored images, ascending, O & 529 of 531 & 146 cells & 98.9--100.0 & 98.5--100.0 \\
Mirrored images, ascending, E & 529 of 531 & 146 cells & 98.9--100.0 & 98.5--100.0 \\
Mirrored images, ascending, N & 10 of 531 & 146 cells & 0.3--4.0 & 0.8--3.7 \\
Mirrored images, ascending, R & 4 of 531 & 146 cells & 0.0--1.9 & 0.2--2.1 \\
Mirrored images, descending, O & 549 of 549 & 141 cells & 100.0--100.0 & 99.2--100.0 \\
Mirrored images, descending, E & 548 of 549 & 141 cells & 99.3--100.0 & 98.8--100.0 \\
Mirrored images, descending, N & 1 of 549 & 141 cells & 0.0--0.7 & 0.0--1.2 \\
Mirrored images, descending, R & 2 of 549 & 141 cells & 0.0--1.4 & 0.0--1.5 \\\addlinespace
Yukon, ascending, UTM & 48 of 48 & 39 blocks & 100.0--100.0 & 91.3--100.0 \\
Yukon, descending, UTM & 48 of 48 & 39 blocks & 100.0--100.0 & 91.3--100.0 \\
Yukon, ascending, Equi7 & 0 of 48 & 39 blocks & 0.0--0.0 & 0.0--8.7 \\
Yukon, ascending, Equi7, repaired & 48 of 48 & 39 blocks & 100.0--100.0 & 91.3--100.0 \\
Yukon, descending, Equi7 & 48 of 48 & 39 blocks & 100.0--100.0 & 91.3--100.0 \\
Iceland, ascending, UTM & 46 of 48 & 28 blocks & 88.7--100.0 & 84.1--99.6 \\
Iceland, descending, UTM & 47 of 48 & 28 blocks & 92.9--100.0 & 87.4--100.0 \\
Iceland, ascending, Equi7 & 0 of 48 & 28 blocks & 0.0--0.0 & 0.0--8.7 \\
Iceland, ascending, Equi7, repaired & 48 of 48 & 28 blocks & 100.0--100.0 & 91.3--100.0 \\
Iceland, descending, Equi7 & 47 of 48 & 28 blocks & 91.5--100.0 & 87.4--100.0 \\
Kamchatka, ascending, UTM & 48 of 48 & 41 blocks & 100.0--100.0 & 91.3--100.0 \\
Kamchatka, descending, UTM & 48 of 48 & 41 blocks & 100.0--100.0 & 91.3--100.0 \\
Kamchatka, ascending, Equi7 & 46 of 48 & 41 blocks & 88.2--100.0 & 84.1--99.6 \\
Kamchatka, descending, Equi7 & 0 of 48 & 41 blocks & 0.0--0.0 & 0.0--8.7 \\
Kamchatka, descending, Equi7, repaired & 48 of 48 & 41 blocks & 100.0--100.0 & 91.3--100.0 \\\addlinespace
Independent, light from the upper half, Equi7 & 0 of 72 & 72 overpasses & 0.0--0.0 & 0.0--5.9 \\
Independent, the same, repaired & 72 of 72 & 72 overpasses & 100.0--100.0 & 94.1--100.0 \\
Independent, the same scenes, UTM & 71 of 72 & 72 overpasses & 94.4--100.0 & 91.5--100.0 \\
Independent, other pass, Equi7 & 64 of 64 & 35 overpasses & 100.0--100.0 & 93.4--100.0 \\
Independent, other pass, UTM & 70 of 72 & 40 overpasses & 92.2--100.0 & 89.2--99.8 \\
\bottomrule
\end{tabular}
\end{table}

\section{The way back to a north-up grid}

The Equi7 raster of this test holds the very pixels of the Equi7 version of T2b3 and is only wider ($340\times340$ pixels), so that it covers the turned square of the UTM grid. The returned images and the direct UTM versions have a correlation of at least 0.977 (VV in dB, median 0.998). Model, seeds and scores are those of T2b3. In the three failing combinations 100.0, 91.7 and 97.9\% are right (Yukon, Iceland, Kamchatka), with a median error of 41, 63 and 25\,m; after the mirror it was 24, 26 and 25\,m (Table~\ref{tab:return}).

\begin{table}[pos=h!]
\centering\footnotesize
\caption{The way back to a north-up grid (T8, TerraMind). Right: places with the right sign (\%), for the returned images with 97.5\% intervals over blocks; Error: median root mean square error in metres without the plane. Direct: the UTM version of the test on the two grids, with one interpolation. Returned: the Equi7 version moved back to the same UTM pixels, two interpolations. Mirror: the repair of Section~4.4 of the main text on the Equi7 version.}
\label{tab:return}
\begin{tabular}{llrrrrrrrrr}
\toprule
 & & \multicolumn{3}{c}{Direct} & \multicolumn{3}{c}{Returned} & \multicolumn{3}{c}{Mirror} \\
\cmidrule(lr){3-5}\cmidrule(lr){6-8}\cmidrule(lr){9-11}
Region & Pass & Right & $r$ & Error & Right & $r$ & Error & Right & $r$ & Error \\
\midrule
Yukon & ascending & 100.0 & 0.93 & 44 & 100.0 (100--100) & 0.88 & 41 & 100.0 & 0.98 & 24 \\
 & descending & 100.0 & 0.88 & 50 & 97.9 (92--100) & 0.87 & 49 & -- & -- & -- \\
Iceland & ascending & 95.8 & 0.84 & 57 & 91.7 (82--98) & 0.72 & 63 & 100.0 & 0.97 & 26 \\
 & descending & 97.9 & 0.73 & 66 & 91.7 (79--100) & 0.73 & 65 & -- & -- & -- \\
Kamchatka & ascending & 100.0 & 0.88 & 39 & 100.0 (100--100) & 0.85 & 35 & -- & -- & -- \\
 & descending & 100.0 & 0.92 & 25 & 97.9 (92--100) & 0.97 & 25 & 100.0 & 0.97 & 25 \\
\bottomrule
\end{tabular}
\end{table}

\section{All directions of the light}
\label{sec:longangle}

A first run with turned images gave no verdict. One of its controls asked that a turn there and back must not cost accuracy; 206 of 230 images were right after it, one fewer than required. Even with this control passed, the first run would not have met the wider rule that we had expected, right for all light from the lower half and inverted for all light from the upper half. Between 15\dg{} and 60\dg{} from the line it was right in 91.3 to 100.0\% with the light below and in 0.0 to 7.8\% with the light above, but with the light vertical the relief was too weak to count as found (median of $|r|$ only 0.04 to 0.08 above chance). Exact quarter turns and diagonal mirrors of the images of Section~4.1 of the main text, which need no interpolation, put the light 71\dg{} to 83\dg{} from the line; there the sign still followed the rule in most images (86.3 to 93.8\% right below the line, 7.5 to 14.5\% above). The range of 15\dg{} to 60\dg{} from the horizontal line was chosen from this run. A second run had this narrower rule and a control with as many interpolations as the test, and the control passed.
In the first run a turn there and back, with enlarged pixels, lowered the median $r$ from 0.96 to 0.56. Figure~2 of the main text shows the result of the second run. Between 15\dg{} and 60\dg{} from the horizontal line, TerraMind is right in 83.6 to 100.0\% of the new images (set F) with the light in the lower half and in 0.0 to 14.8\% with the light in the upper half. All 32 combinations of angle, side and pass have the label that the rule predicts. The images from known cells (set D) agree (91.2 to 100.0\% and 1.0 to 8.2\%). The change happens within 15\dg{} of the horizontal line. The first run, with steps of 2.5\dg{} there, shows where (Table~\ref{tab:nearline}). A logistic curve puts the change 5.7\dg{} (ascending) and 5.9\dg{} (descending) \emph{above} the line for light from the side where the radar of that pass really stands, and 1.8 and 0.9\dg{} above it for light from the other side. Two of the four lie beyond 5\dg, so by our own rule we may not say that the change lies at the horizontal line. Exactly on the line, 54.4 to 98.4\% are right, and beyond 60\dg{} the answers become less certain. For these two ranges the turned images give no claim. On the line the two sides differ: light from the side where the radar of that pass really stands is read right in 93.1 to 98.4\%, light from the other side in 54.4 to 62.7\% (Table~\ref{tab:angles}), so something weaker than the half of the image also takes part. Most of the natural angles of Sentinel-1 lie within 15\dg{} of the line; there the evidence is
that of Section~4.1 of the main text, with exact mirrors and no interpolation.

\begin{table}[pos=h!]
\centering\small
\caption{TerraMind on turned images (T2r): images with the right sign (\%); $^{n}$no relief found, $^{u}$unclear. $\delta$: angle of the light below the horizontal line. F: images from cells that no earlier step had used (61 ascending, 79 descending); D: images from known cells (102 and 97), nearly all of them images of T1.}
\label{tab:angles}
\begin{tabular}{r*{8}{r}}
\toprule
 & \multicolumn{4}{c}{Light from the right side} & \multicolumn{4}{c}{Light from the left side} \\
\cmidrule(lr){2-5}\cmidrule(lr){6-9}
$\delta$ & F asc & F desc & D asc & D desc & F asc & F desc & D asc & D desc \\
\midrule
$-$90\textdegree & 26.2$^{n}$ & 24.1$^{n}$ & 20.6$^{n}$ & 28.9$^{n}$ & 26.2$^{n}$ & 24.1$^{n}$ & 20.6$^{n}$ & 28.9$^{n}$ \\
$-$75\textdegree & 23.0$^{n}$ & 11.4 & 13.7 & 28.9 & 19.7$^{n}$ & 8.9 & 20.6 & 20.6 \\
$-$60\textdegree & 14.8 & 6.3 & 3.9 & 8.2 & 14.8 & 3.8 & 2.9 & 6.2 \\
$-$45\textdegree & 9.8 & 2.5 & 4.9 & 2.1 & 4.9 & 0.0 & 1.0 & 2.1 \\
$-$30\textdegree & 6.6 & 0.0 & 2.0 & 2.1 & 3.3 & 3.8 & 1.0 & 1.0 \\
$-$15\textdegree & 4.9 & 2.5 & 2.9 & 4.1 & 4.9 & 5.1 & 2.0 & 1.0 \\
0\textdegree & 60.7$^{u}$ & 93.7 & 62.7 & 96.9 & 98.4 & 54.4$^{u}$ & 93.1 & 59.8$^{u}$ \\
$+$15\textdegree & 98.4 & 100.0 & 99.0 & 99.0 & 98.4 & 93.7 & 98.0 & 100.0 \\
$+$30\textdegree & 95.1 & 100.0 & 98.0 & 97.9 & 96.7 & 96.2 & 97.1 & 99.0 \\
$+$45\textdegree & 95.1 & 97.5 & 98.0 & 97.9 & 86.9 & 98.7 & 99.0 & 96.9 \\
$+$60\textdegree & 83.6 & 98.7 & 96.1 & 93.8 & 86.9 & 98.7 & 91.2 & 94.8 \\
$+$75\textdegree & 73.8$^{n}$ & 89.9 & 86.3 & 83.5 & 67.2$^{n}$ & 79.7 & 86.3 & 82.5 \\
$+$90\textdegree & 55.7$^{n}$ & 65.8$^{n}$ & 82.4$^{n}$ & 74.2$^{n}$ & 55.7$^{n}$ & 65.8$^{n}$ & 82.4$^{n}$ & 74.2$^{n}$ \\
\bottomrule
\end{tabular}

\smallskip
{\footnotesize At $\pm90$\dg{} there is no side; the same images stand in both halves of the table.}
\end{table}

\begin{table}[pos=h!]
\centering\footnotesize
\caption{Near the horizontal line, first run with turned images (T2a, no verdict; 230 images, 115 per pass): images with the right sign (\%). $\delta$: angle of the light below the line, negative above it. Natural side: the side where the radar of that pass really stands. $^{u}$Unclear, $^{i}$inverted; the others are labelled right.}
\label{tab:nearline}
\begin{tabular}{rrrrr}
\toprule
 & \multicolumn{2}{c}{Light from the natural side} & \multicolumn{2}{c}{Light from the other side} \\
\cmidrule(lr){2-3}\cmidrule(lr){4-5}
$\delta$ (\dg) & Ascending & Descending & Ascending & Descending \\
\midrule
$+$10.0 & 96.5 & 99.1 & 99.1 & 97.4 \\
$+$7.5 & 96.5 & 99.1 & 98.3 & 97.4 \\
$+$5.0 & 97.4 & 99.1 & 97.4 & 94.8 \\
$+$2.5 & 95.7 & 97.4 & 90.4 & 82.6 \\
0 & 95.7 & 95.7 & 63.5 & 62.6 \\
$-$2.5 & 87.0 & 88.7 & 35.7$^{i}$ & 34.8$^{i}$ \\
$-$5.0 & 60.0$^{u}$ & 59.1$^{u}$ & 18.3$^{i}$ & 13.9$^{i}$ \\
$-$7.5 & 27.0$^{i}$ & 21.7$^{i}$ & 7.8$^{i}$ & 4.3$^{i}$ \\
$-$10.0 & 10.4$^{i}$ & 13.0$^{i}$ & 2.6$^{i}$ & 2.6$^{i}$ \\
\bottomrule
\end{tabular}
\end{table}

\section{What in the image carries the relief}
\label{sec:carrier}

The same run showed where the relief is read. The images were split into a coarse part (a Gaussian filter of three pixels) and the remaining fine part, which holds detail below about 160\,m. When the two parts are mirrored differently, the sign follows the fine part. The fine part
alone gives relief with $|\tilde r|$ of 0.90 to 0.96, right on untouched images (96.7--100.0\%) and inverted on mirrored ones (1.0--8.2\%); the coarse part alone gives
no relief in seven of eight sets of images and a weak one with the right sign in the remaining one ($|\tilde r|$ 0.13 to 0.23 in all eight), so we do not say that it gives none (Table~\ref{tab:bands}).

What in the fine part gives the direction, we could not establish. Five attempts in the first run to separate shading from grain led to no reading. The second run used three dates of the same ground: slopes stay the same from date to date, grain changes. The mean of the three dates, mirrored north--south, is read upside down (8.8 to 9.1\% right). When what is special to one unmirrored date is added to it, it is read right (81.2 to 87.0\%). In the opposite mixture the answer is right as well (71.2 to 85.7\%). By its rule this test gave no reading (Table~\ref{tab:dates}). Looking at it afterwards, we only take from it that something special to a single date takes part, so slopes that stay the same do not describe all that the model reads.

\begin{table}[pos=h!]
\centering\footnotesize
\caption{TerraMind on images whose coarse part (Gaussian of three pixels) and fine part come from different mirror states (T2r). Images with the right sign (\%), median $r$ in brackets, scored on the terrain of the fine part where there is one. O: untouched; E, N, R: mirrors and half turn. $^{n}$No relief found. Sets F and D as in Table~\ref{tab:angles}.}
\label{tab:bands}
\begin{tabular}{lrrrr}
\toprule
Image & F ascending & F descending & D ascending & D descending \\
\midrule
coarse O, fine N & 8.2 ($-$0.86) & 1.3 ($-$0.88) & 2.0 ($-$0.89) & 1.0 ($-$0.91) \\
coarse O, fine R & 1.6 ($-$0.83) & 0.0 ($-$0.82) & 2.0 ($-$0.91) & 0.0 ($-$0.84) \\
coarse N, fine O & 96.7 (0.89) & 94.9 (0.86) & 98.0 (0.92) & 96.9 (0.89) \\
coarse N, fine E & 98.4 (0.86) & 96.2 (0.87) & 96.1 (0.89) & 100.0 (0.92) \\
fine O alone & 96.7 (0.94) & 100.0 (0.95) & 100.0 (0.96) & 100.0 (0.96) \\
fine N alone & 8.2 ($-$0.90) & 1.3 ($-$0.93) & 2.9 ($-$0.95) & 1.0 ($-$0.95) \\
coarse O alone & 21.3 ($-$0.13)$^{n}$ & 72.2 (0.18)$^{n}$ & 27.5 ($-$0.14)$^{n}$ & 90.7 (0.23) \\
coarse N alone & 9.8 ($-$0.19)$^{n}$ & 77.2 (0.13)$^{n}$ & 16.7 ($-$0.17)$^{n}$ & 79.4 (0.16)$^{n}$ \\
\bottomrule
\end{tabular}
\end{table}

\begin{table}[pos=h!]
\centering\footnotesize
\caption{TerraMind on three dates of the same ground (T2r). Mean: mean of the three dates; date: what one date has beyond this mean. The rule had names only for the case that both mixtures follow the mean or both follow the date; one of each means no reading. Images with the right sign (\%), median $r$ in brackets, scored on the terrain of the mean.}
\label{tab:dates}
\begin{tabular}{lrr}
\toprule
Image & Ascending (77 places) & Descending (80 places) \\
\midrule
mean O, date O (the real image) & 100.0 (0.98) & 100.0 (0.97) \\
mean N, date N (its mirror) & 2.6 ($-$0.96) & 0.0 ($-$0.97) \\
mean O, date N & 85.7 (0.75) & 71.2 (0.64) \\
mean N, date O & 87.0 (0.65) & 81.2 (0.57) \\
mean O alone & 98.7 (0.96) & 100.0 (0.97) \\
mean N alone & 9.1 ($-$0.95) & 8.8 ($-$0.95) \\
\bottomrule
\end{tabular}
\end{table}

\paragraph{A narrower fine part} The rule of T2r also asked to report the fine part alone for narrower filters. With a Gaussian of 1 or 1.5 pixels no relief is found. With 2 pixels it is: 86.9 and 93.7\% right for the untouched image (ascending and descending) and 6.6 and 17.7\% for its north--south mirror.

\paragraph{Flat answers} Of the 14{,}546 answers of T2r 100 are flat, that is, without any relief; they count as not right. In 20 of the 176 sets of images there are more than 2\%, at most 7 of 79. This count was planned before any answer was read.

\paragraph{The five arms of T2a} They were meant to show what in the image gives the direction and gave no reading. Images made from the true heights (C, and M with the grain size of real images) and real images with new grain (N) were not read well enough to be used: at most 53.8 (C), 61.2 (M) and 50.0\% (N) of the tuning images were right, and 90\% were needed. Images whose coarse part was reversed in brightness (P) missed a control: for the mirrored one no relief was found on the ascending pass (0.07 above chance). The prediction for them was wrong as well: with the brightness of the coarse part reversed, the untouched image should have been read upside down, but it was still right in 90.4 and 79.1\% (ascending, descending). This agrees with the later result that the relief is read from the fine part. Images made of two mirror states (H) missed their controls.

\section{Networks trained by us}

\begin{figure}[pos=h!]
\centering
\includegraphics[width=.93\linewidth]{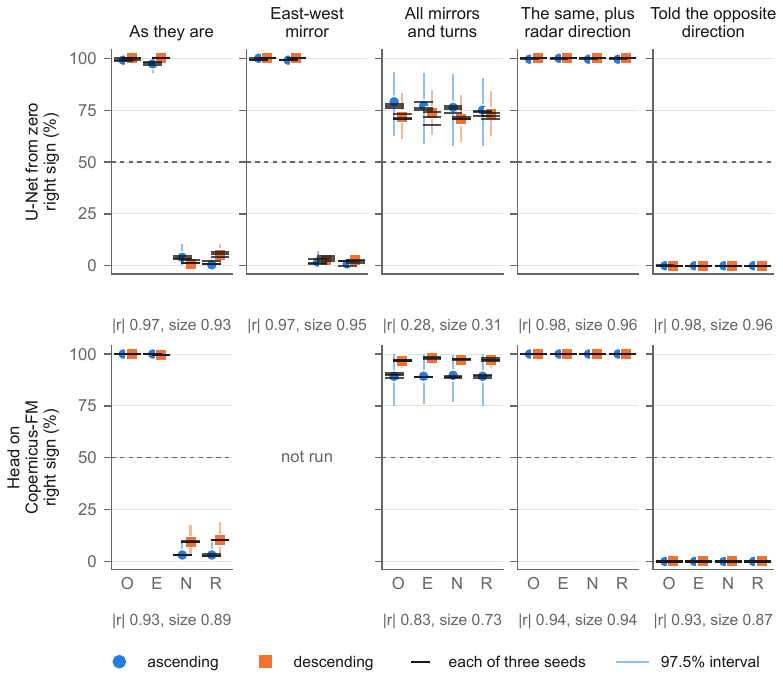}
\caption{Effect of the training images on our networks. Share of test images with the right sign of relief for the untouched image (O), the east--west mirror (E), the north--south mirror (N) and the half turn (R). Columns: what was done to the training images. Last column: the network of the fourth column is told the opposite direction of the radar. Large markers: mean of the height maps of three networks; vertical bars: 97.5\% intervals; short lines: each network alone. $|r|$ in the figure: absolute value of the median $r$, $|\tilde r|$ in the text. All networks in this figure were trained for 40 epochs; for the longer training of the U-Net and for the added controls see Table~\ref{tab:regimes}.}
\label{fig:regimes}
\end{figure}

Further parts were added after earlier results were known, each with its rule fixed before its networks were trained: the direction as an input for the head on Copernicus-FM (after the U-Net); the U-Net with all mirrors and turns trained four times as long (160 epochs) and the head on SSL4EO-S12 (after both); the U-Net with images as they are trained four times as long (after these); and three U-Nets that separate what mirrors and turns do. One is trained on images that are \emph{all mirrored north--south}, so that the light always comes from the upper half. One is trained on \emph{images as they are plus the direction of the radar}, without mirrors and turns. The last is trained with those four of the eight mirrors and turns that keep the light of an image in the \emph{lower half only}: the orientation of terrain, drainage and grain changes from image to image, but the half of the image that the light comes from does not. Table~\ref{tab:netlist} lists the networks at 10\,m, Table~\ref{tab:regimes} and Fig.~\ref{fig:regimes} give the results, Table~\ref{tab:gridnets} those on the two grids and Table~\ref{tab:seeds} those of each seed.

\begin{table}[pos=h!]
\centering
\caption{The networks trained by us, each with three random seeds; for the U-Net with images as they are plus the direction, seven more were added later (T10, Table~\ref{tab:tenseeds}). Direction: the direction of the radar is an input. Added: after earlier results were known (T3 to T8 are tests of Table~\ref{tab:log}). Gate: the networks had to pass the gate before the test images were opened. Tuning: untouched tuning images with the right sign (\%; for the network trained on mirrored images, mirrored ones). Where there was no gate, this was counted after the tests. The six U-Nets trained at 20\,m for T4b are not listed; they are described in Section~\ref{sec:published}.}
\label{tab:netlist}
\small
\begin{tabular}{lccccr}
\toprule
Training images & Epochs & Direction & Rule & Gate & Tuning \\
\midrule
\multicolumn{6}{l}{\emph{U-Net from zero}} \\
as they are & 40 & no & planned & yes & 99.6 \\
east--west mirror & 40 & no & planned & no & 99.6 \\
all mirrors and turns & 40 & no & planned & no & 77.5 \\
all mirrors and turns & 40 & yes & planned & no & 100.0 \\
all mirrors and turns & 160 & no & added (T5) & no & 93.3 \\
as they are & 160 & no & added (T5) & yes & 99.8 \\
all mirrored north--south & 40 & no & added (T7) & yes & 99.6 \\
as they are & 40 & yes & added (T7) & yes & 100.0 \\
lower half only & 40 & no & added (T8) & yes & 99.8 \\
\multicolumn{6}{l}{\emph{Head on Copernicus-FM}} \\
as they are & 40 & no & planned & yes & 98.7 \\
all mirrors and turns & 40 & no & planned & no & 96.0 \\
all mirrors and turns & 40 & yes & added (T3) & no & 100.0 \\
\multicolumn{6}{l}{\emph{Head on SSL4EO-S12}} \\
as they are & 40 & no & added (T5) & yes & 99.6 \\
all mirrors and turns & 40 & no & added (T5) & no & 94.4 \\
\bottomrule
\end{tabular}
\end{table}

Those trained on images as they are passed the gate (99.6\% of the tuning images right for the U-Net, 98.7\% for the head on Copernicus-FM, 99.6\% for the head on SSL4EO-S12).

\emph{Trained on images as they are,} the U-Net makes the error of TerraMind. With the light from the upper half, 0.4 to 5.4\% of the test images are right, and on the two map grids it fails in the same three combinations (0.0, 2.1 and 0.0\%). East--west mirrors in training do not help (0.9 to 2.7\%), as expected, since they keep the light in the lower half. The head on the frozen encoder of Copernicus-FM behaves in the same way (3.1 to 10.3\% with the light from the upper half; 2.1, 2.1 and
0.0\% on the grid), and so does the head on the frozen encoder of SSL4EO-S12 (2.7 to 7.6\%; 0.0, 0.0 and 0.0\%). The error is therefore not special to TerraMind or to the way in which it generates heights. These shares are for ground with at least 100\,m of relief. Counted afterwards on all 936 test images, flatter ones included, the shares with the light from the upper half are higher, 4.0 to 12.9\% for the U-Net and 15.4 to 24.6\% for the heads, and all are still labelled inverted (Table~\ref{tab:every}).

\emph{Trained on images that are all mirrored north--south,} the same U-Net fails the other way round. This control was added later. It changes the side of the light and keeps the variety of the images: now the light always comes from the upper half. Only 1.3 to 5.4\% of the test images are right with the light from the lower half, but 96.9 to 100.0\% with the light from the upper half. On the two grids the network is right at 97.9 to 100.0\% of the places in the three combinations in which the other networks fail, and at 0.0 to 12.5\% in the other nine. The side of the light in the training images determines the direction of the bias of our U-Net. The mirror also turns terrain, drainage and grain upside down. The orientation of the terrain alone cannot explain the result, though: on the Equi7 grid the two passes show the same ground in the same orientation, and in every region the network reads one pass right and the other upside down, as the light changes sides.

\emph{Trained with mirrors and turns that keep the light in the lower half,} the U-Net still inverts. This second control, also added later, does the reverse of the first: every training image is mirrored and turned at random, so terrain, drainage and grain lie in many directions and the images are more varied, but only in the four of the eight ways in which the light stays in the lower half. The network reads untouched images as well as before (99.8\% of the tuning images right), and with the light from the upper half only 0.4 to 1.8\% of the test images are right. On the two grids it is right at none of the places in the three combinations and at 93.8 to 100.0\% in the other nine; each of its three networks alone is right at 0.0 to 2.1\% in the three combinations (Tables~\ref{tab:controls} and~\ref{tab:gridseeds}). For this U-Net it is therefore not the variety of the images or the changing orientation of the terrain that removes the inversion, but training images with the light from the upper half. One thing this control cannot offer is terrain that lies upside down with the light still below, because for a single image that is impossible.

\emph{Trained with all mirrors and turns,} no network is labelled inverted any more, in no orientation and in no combination on the grids. This does not mean that every answer is right: the head on SSL4EO-S12 is at chance in Kamchatka, descending, on the Equi7 grid (47.9\%), and Table~\ref{tab:regimes} shows how much the U-Net still misses. The gain in relief with its sign ($+1$ is the true relief, $-1$ its mirror image) is 0.86 to 0.95 for the U-Net and 1.17 to 1.20 for the head on Copernicus-FM. The
networks differ only in the mirrors and turns of their training images. These change the direction of the light, but also the orientation of terrain and grain and the variety of the images. The two controls above show that for the sign of the relief it is the side of the light that counts. The independent scenes agree: with the light from the upper half, every network trained with the light in the lower half only (as they are, east--west mirror, lower half only) is right at no more than 1.4\% of the places, and at no less than 97.2\% otherwise; the network trained on mirrored images does the opposite (100.0 and at most 9.7\%; Table~\ref{tab:freshnets}). One prediction for the independent scenes failed: the U-Net with all mirrors and turns after 40 epochs was expected to be right in all four sets, but in three of them no relief is found, also in the one lit from the upper half (79.2\%), so its shares there say little.

A longer training on north-up images did not remove the inversion of our U-Net (a control added later): after four times as many steps on images as they are, it still has only 5.8 to 10.3\% of the test images right with the light from the upper half (16.5 to 23.0\% on all test images, flatter ones included and counted afterwards), and 0.0, 2.1 and 0.0\% of the places in the three combinations.

What is left without the rule depends on the network and on the length of the training. By the rule set for this question, which looks at the mirrored test images only, the U-Net and the head on Copernicus-FM still have a true cue to the sign. After 40 epochs, the length used for all networks unless we say otherwise, the U-Net has lost most of its skill: 70.5 to 79.0\% of the test images are right, but its answers have only 0.31 of the size of the true relief and a typical $|\tilde r|$ of 0.28, and in Iceland and Kamchatka it is close to chance
(47.9 to 60.4\%). On the two grids only one of its twelve combinations is labelled right; four are unclear, and in seven no relief is found. In most of them it is close to this last limit, so its shares there, and the label of a single combination, say little. The head on Copernicus-FM keeps most of the relief: 89.3 to 98.2\% right in every orientation, a typical $|\tilde r|$ of 0.83, and 77.1 to 100.0\% in the twelve combinations of the two grids. With four times the training steps the U-Net reads the relief again (Section~4.5 of the main text), so the loss is
mostly one of training time.

\begin{table}[pos=h!]
\centering
\caption{Networks trained by us. Every value is read from the mean of the height maps of three networks (three seeds), not from a mean of three shares. Images with the right sign (\%) with the light from the lower half (O, E) and the upper half (N, R), range over the conditions and passes; absolute value of the median $r$ and median size of the answers, averaged over the eight combinations of condition and pass; places with the right sign (\%) in the three combinations of the Equi7 grid with the light from the upper half (Yukon ascending / Iceland ascending /
Kamchatka descending) and range over the other nine. In brackets: how many of the 12 combinations on the two grids are labelled right, where the labels are not all right or inverted; the other labels are unclear or no relief found. Intervals and labels are in Table~\ref{tab:netintervals} (all mirrors and turns), \ref{tab:netintervalsb} and Tables~\ref{tab:controls} and~\ref{tab:controlsdir} (added controls), the gain is in Table~\ref{tab:gain}.}
\label{tab:regimes}
\tabsmall
\setlength{\tabcolsep}{2.6pt}
\begin{tabular}{lcccccc}
\toprule
 & \multicolumn{4}{c}{Test images} & \multicolumn{2}{c}{Two map grids} \\
\cmidrule(lr){2-5}\cmidrule(lr){6-7}
Training images & O, E & N, R & $|\tilde r|$ & Size & Upper half & Other nine \\
\midrule
\multicolumn{7}{l}{\emph{U-Net from zero}} \\
as they are & 97.3--100.0 & 0.4--5.4 & 0.97 & 0.93 & 0.0 / 2.1 / 0.0 & 97.9--100.0 \\
the same, $4\times$ the steps & 98.2--100.0 & 5.8--10.3 & 0.97 & 0.89 & 0.0 / 2.1 / 0.0 & 95.8--100.0 \\
east--west mirror & 99.1--100.0 & 0.9--2.7 & 0.97 & 0.95 & 0.0 / 2.1 / 0.0 & 95.8--100.0 \\
all mirrored north--south & 1.3--5.4 & 96.9--100.0 & 0.97 & 0.93 & 100.0 / 97.9 / 100.0 & 0.0--12.5 \\
lower half only & 99.6--100.0 & 0.4--1.8 & 0.97 & 0.95 & 0.0 / 0.0 / 0.0 & 93.8--100.0 \\
as they are, with direction & 100.0 & 99.6--100.0 & 0.97 & 0.96 & 100.0 / 100.0 / 83.3 & 100.0 \\
all mirrors, turns (1/12) & 71.9--79.0 & 70.5--76.3 & 0.28 & 0.31 & 79.2 / 50.0 / 60.4 & 47.9--85.4 \\
the same, $4\times$ the steps & 91.1--96.0 & 92.4--96.0 & 0.91 & 0.84 & 89.6 / 89.6 / 85.4 & 75.0--97.9 \\
all, with direction & 99.6--100.0 & 99.6--100.0 & 0.98 & 0.96 & 100.0 / 100.0 / 100.0 & 100.0 \\
all, opposite direction & 0.0 & 0.0 & 0.98 & 0.96 & 0.0 / 0.0 / 0.0 & 0.0 \\\addlinespace
\multicolumn{7}{l}{\emph{Head on Copernicus-FM}} \\
as they are & 99.6--100.0 & 3.1--10.3 & 0.93 & 0.89 & 2.1 / 2.1 / 0.0 & 97.9--100.0 \\
all mirrors, turns & 89.3--98.2 & 89.3--97.3 & 0.83 & 0.73 & 85.4 / 77.1 / 83.3 & 87.5--100.0 \\
all, with direction & 100.0 & 100.0 & 0.94 & 0.94 & 100.0 / 100.0 / 100.0 & 100.0 \\
all, opposite direction & 0.0 & 0.0 & 0.93 & 0.87 & 0.0 / 0.0 / 0.0 & 0.0 \\\addlinespace
\multicolumn{7}{l}{\emph{Head on SSL4EO-S12}} \\
as they are & 99.1--100.0 & 2.7--7.6 & 0.95 & 0.90 & 0.0 / 0.0 / 0.0 & 97.9--100.0 \\
all mirrors, turns (11/12) & 84.4--92.0 & 85.3--89.3 & 0.82 & 0.67 & 66.7 / 72.9 / 47.9 & 72.9--97.9 \\
\bottomrule
\end{tabular}
\end{table}

\begin{table}[pos=h!]
\centering\scriptsize
\setlength{\tabcolsep}{3.5pt}
\caption{Places with the right sign of relief (\%) on the two map grids, 48 places per row. Training images: 1, as they are; $1^{*}$, the same with four times the steps; 2, east--west mirror; 3, all mirrors and turns; $3^{*}$, the same with four times the steps; 4, all plus the direction of the radar; 5, network 4 told the opposite direction. Read from the mean of the height maps of three networks.}
\label{tab:gridnets}
\begin{tabular}{ll*{13}{r}}
\toprule
 & & \multicolumn{7}{c}{U-Net from zero} & \multicolumn{4}{c}{Head on Copernicus-FM} & \multicolumn{2}{c}{SSL4EO-S12} \\
\cmidrule(lr){3-9}\cmidrule(lr){10-13}\cmidrule(lr){14-15}
Region & Pass, grid & 1 & $1^{*}$ & 2 & 3 & $3^{*}$ & 4 & 5 & 1 & 3 & 4 & 5 & 1 & 3 \\
\midrule
Yukon & ascending, UTM & 100.0 & 100.0 & 100.0 & 85.4 & 97.9 & 100.0 & 0.0 & 100.0 & 100.0 & 100.0 & 0.0 & 100.0 & 97.9 \\
 & descending, UTM & 100.0 & 100.0 & 100.0 & 62.5 & 93.8 & 100.0 & 0.0 & 100.0 & 97.9 & 100.0 & 0.0 & 100.0 & 89.6 \\
 & ascending, Equi7 & 0.0 & 0.0 & 0.0 & 79.2 & 89.6 & 100.0 & 0.0 & 2.1 & 85.4 & 100.0 & 0.0 & 0.0 & 66.7 \\
 & descending, Equi7 & 100.0 & 100.0 & 100.0 & 72.9 & 91.7 & 100.0 & 0.0 & 100.0 & 100.0 & 100.0 & 0.0 & 100.0 & 97.9 \\\addlinespace
Iceland & ascending, UTM & 97.9 & 97.9 & 97.9 & 47.9 & 93.8 & 100.0 & 0.0 & 100.0 & 97.9 & 100.0 & 0.0 & 100.0 & 72.9 \\
 & descending, UTM & 97.9 & 97.9 & 95.8 & 56.2 & 81.2 & 100.0 & 0.0 & 97.9 & 87.5 & 100.0 & 0.0 & 100.0 & 75.0 \\
 & ascending, Equi7 & 2.1 & 2.1 & 2.1 & 50.0 & 89.6 & 100.0 & 0.0 & 2.1 & 77.1 & 100.0 & 0.0 & 0.0 & 72.9 \\
 & descending, Equi7 & 100.0 & 100.0 & 100.0 & 58.3 & 75.0 & 100.0 & 0.0 & 100.0 & 91.7 & 100.0 & 0.0 & 100.0 & 83.3 \\\addlinespace
Kamchatka & ascending, UTM & 100.0 & 95.8 & 100.0 & 50.0 & 85.4 & 100.0 & 0.0 & 97.9 & 89.6 & 100.0 & 0.0 & 97.9 & 81.2 \\
 & descending, UTM & 100.0 & 97.9 & 100.0 & 52.1 & 85.4 & 100.0 & 0.0 & 100.0 & 97.9 & 100.0 & 0.0 & 100.0 & 85.4 \\
 & ascending, Equi7 & 100.0 & 100.0 & 100.0 & 58.3 & 81.2 & 100.0 & 0.0 & 100.0 & 91.7 & 100.0 & 0.0 & 100.0 & 95.8 \\
 & descending, Equi7 & 0.0 & 0.0 & 0.0 & 60.4 & 85.4 & 100.0 & 0.0 & 0.0 & 83.3 & 100.0 & 0.0 & 0.0 & 47.9 \\
\bottomrule
\end{tabular}
\end{table}

\begin{table}[pos=h!]
\centering\scriptsize
\setlength{\tabcolsep}{4pt}
\caption{Test images with the right sign (\%) for each of the three seeds alone. The tables of the main text read the sign from the mean of the three height maps, so their values are not the means of these shares. The two map grids are in Table~\ref{tab:gridseeds}.}
\label{tab:seeds}
\begin{tabular}{llr*{8}{r}}
\toprule
 & & & \multicolumn{4}{c}{Ascending} & \multicolumn{4}{c}{Descending} \\
\cmidrule(lr){4-7}\cmidrule(lr){8-11}
Network & Training images & Seed & O & E & N & R & O & E & N & R \\
\midrule
U-Net & as they are & 0 & 98.7 & 96.9 & 4.9 & 0.9 & 99.1 & 100.0 & 1.3 & 6.7 \\
 &  & 1 & 99.1 & 97.8 & 3.6 & 2.2 & 100.0 & 100.0 & 1.3 & 5.8 \\
 &  & 2 & 100.0 & 98.2 & 3.1 & 0.9 & 100.0 & 100.0 & 2.7 & 4.0 \\
 & east--west mirror & 0 & 100.0 & 99.1 & 0.9 & 2.2 & 100.0 & 100.0 & 3.1 & 1.3 \\
 &  & 1 & 99.1 & 99.1 & 3.1 & 0.0 & 100.0 & 100.0 & 2.2 & 2.2 \\
 &  & 2 & 99.1 & 99.1 & 1.3 & 2.2 & 100.0 & 100.0 & 4.5 & 2.7 \\
 & all mirrors and turns & 0 & 75.9 & 75.9 & 75.4 & 72.3 & 73.2 & 67.9 & 71.9 & 70.5 \\
 &  & 1 & 78.1 & 79.0 & 76.8 & 74.1 & 70.5 & 74.1 & 70.5 & 72.3 \\
 &  & 2 & 77.2 & 75.0 & 73.7 & 74.6 & 71.0 & 71.9 & 70.5 & 73.7 \\
 & all, with direction & 0 & 100.0 & 99.6 & 100.0 & 100.0 & 100.0 & 100.0 & 100.0 & 100.0 \\
 &  & 1 & 100.0 & 100.0 & 100.0 & 100.0 & 100.0 & 100.0 & 100.0 & 100.0 \\
 &  & 2 & 99.6 & 100.0 & 99.6 & 99.6 & 100.0 & 100.0 & 100.0 & 100.0 \\
 & all, opposite direction & 0 & 0.4 & 0.0 & 0.0 & 0.0 & 0.0 & 0.0 & 0.0 & 0.0 \\
 &  & 1 & 0.0 & 0.0 & 0.0 & 0.0 & 0.0 & 0.0 & 0.0 & 0.0 \\
 &  & 2 & 0.0 & 0.0 & 0.0 & 0.0 & 0.0 & 0.0 & 0.0 & 0.0 \\
U-Net, longer & as they are & 0 & 99.1 & 98.7 & 10.3 & 6.7 & 99.6 & 100.0 & 9.8 & 13.4 \\
 &  & 1 & 98.7 & 97.8 & 8.0 & 5.8 & 100.0 & 99.6 & 8.9 & 11.6 \\
 &  & 2 & 98.7 & 97.3 & 8.0 & 4.9 & 98.7 & 100.0 & 9.4 & 8.9 \\
 & all mirrors and turns & 0 & 89.7 & 90.6 & 90.6 & 89.3 & 92.0 & 92.4 & 90.2 & 95.1 \\
 &  & 1 & 92.9 & 91.1 & 93.8 & 92.0 & 96.0 & 94.6 & 94.2 & 95.5 \\
 &  & 2 & 92.0 & 92.4 & 91.5 & 91.5 & 94.2 & 95.1 & 94.2 & 96.0 \\
U-Net, controls & all mirrored north--south & 0 & 5.8 & 0.9 & 99.1 & 96.9 & 1.3 & 7.1 & 100.0 & 99.6 \\
 &  & 1 & 2.7 & 0.9 & 99.1 & 97.3 & 1.8 & 5.8 & 100.0 & 100.0 \\
 &  & 2 & 3.6 & 0.4 & 98.7 & 98.2 & 1.8 & 4.9 & 100.0 & 100.0 \\
 & mirrors and turns, lower half only & 0 & 99.6 & 100.0 & 0.0 & 0.9 & 100.0 & 100.0 & 0.4 & 1.3 \\
 &  & 1 & 99.6 & 99.1 & 0.4 & 0.0 & 100.0 & 100.0 & 2.2 & 0.0 \\
 &  & 2 & 99.1 & 98.7 & 1.3 & 0.4 & 100.0 & 100.0 & 1.8 & 1.3 \\
 & as they are, with direction & 0 & 100.0 & 99.6 & 99.6 & 100.0 & 100.0 & 100.0 & 100.0 & 100.0 \\
 &  & 1 & 100.0 & 100.0 & 99.6 & 99.6 & 100.0 & 100.0 & 100.0 & 100.0 \\
 &  & 2 & 99.6 & 99.6 & 99.6 & 99.6 & 100.0 & 100.0 & 100.0 & 100.0 \\
 & as they are, opposite direction & 0 & 0.4 & 0.0 & 0.0 & 0.4 & 0.0 & 0.0 & 0.0 & 0.0 \\
 &  & 1 & 0.0 & 0.0 & 0.0 & 0.0 & 0.0 & 0.0 & 0.0 & 0.0 \\
 &  & 2 & 0.0 & 0.0 & 0.0 & 0.0 & 0.0 & 0.0 & 0.0 & 0.0 \\
Copernicus-FM & as they are & 0 & 100.0 & 100.0 & 3.1 & 3.6 & 100.0 & 99.6 & 9.4 & 10.3 \\
 &  & 1 & 100.0 & 100.0 & 3.1 & 2.7 & 100.0 & 99.6 & 9.8 & 10.3 \\
 &  & 2 & 100.0 & 100.0 & 3.1 & 2.7 & 100.0 & 99.6 & 9.4 & 10.3 \\
 & all mirrors and turns & 0 & 88.4 & 88.8 & 89.3 & 89.3 & 96.9 & 97.8 & 97.8 & 96.9 \\
 &  & 1 & 89.7 & 88.8 & 88.8 & 89.7 & 96.9 & 98.2 & 97.8 & 98.2 \\
 &  & 2 & 90.6 & 88.8 & 88.4 & 88.4 & 96.4 & 98.7 & 97.3 & 97.3 \\
 & all, with direction & 0 & 100.0 & 100.0 & 100.0 & 100.0 & 100.0 & 100.0 & 100.0 & 100.0 \\
 &  & 1 & 100.0 & 100.0 & 100.0 & 100.0 & 100.0 & 100.0 & 100.0 & 100.0 \\
 &  & 2 & 100.0 & 100.0 & 100.0 & 100.0 & 100.0 & 100.0 & 100.0 & 100.0 \\
 & all, opposite direction & 0 & 0.0 & 0.0 & 0.0 & 0.0 & 0.0 & 0.0 & 0.0 & 0.0 \\
 &  & 1 & 0.0 & 0.0 & 0.0 & 0.0 & 0.0 & 0.0 & 0.0 & 0.0 \\
 &  & 2 & 0.0 & 0.0 & 0.0 & 0.0 & 0.0 & 0.0 & 0.0 & 0.0 \\
SSL4EO-S12 & as they are & 0 & 99.1 & 100.0 & 2.7 & 6.2 & 100.0 & 100.0 & 8.0 & 6.7 \\
 &  & 1 & 99.1 & 100.0 & 2.2 & 6.2 & 100.0 & 100.0 & 8.0 & 6.7 \\
 &  & 2 & 99.1 & 99.6 & 2.7 & 5.8 & 100.0 & 100.0 & 7.6 & 6.2 \\
 & all mirrors and turns & 0 & 86.6 & 86.6 & 85.3 & 85.7 & 92.0 & 92.0 & 89.3 & 86.2 \\
 &  & 1 & 88.4 & 83.9 & 87.5 & 83.9 & 88.8 & 92.4 & 85.7 & 90.6 \\
 &  & 2 & 88.8 & 84.8 & 86.6 & 85.7 & 89.7 & 92.9 & 88.8 & 89.7 \\
\bottomrule
\end{tabular}
\end{table}

\begin{table}[pos=h!]
\centering\footnotesize
\caption{Networks trained with all mirrors and turns: images or places with the right sign (\%), with 97.5\% intervals over groups or blocks. Labels: right, if nothing else is said; $^{u}$unclear; $^{n}$no relief found: the median of $|r|$ exceeds the value with the heights of another place by less than the 0.10 that were needed. The seven cases, with the median $r$ and this excess: Yukon, ascending, UTM, 0.28 and 0.07; Yukon, ascending, Equi7, 0.32 and 0.09; Iceland, ascending, UTM, $-$0.01 and 0.05; Iceland, ascending, Equi7, 0.02 and 0.02; Kamchatka, ascending, UTM, 0.00 and 0.09; Kamchatka, ascending, Equi7, 0.07 and 0.06; Kamchatka, descending, Equi7, 0.11 and 0.05.}
\label{tab:netintervals}
\setlength{\tabcolsep}{5pt}
\begin{tabular}{llrrrr}
\toprule
 & & U-Net & U-Net, $4\times$ the steps & Copernicus-FM & SSL4EO-S12 \\
\midrule
Ascending & O & 79.0 (63--94) & 91.1 (80--100) & 89.3 (75--100) & 87.9 (74--98) \\
 & E & 77.2 (59--93) & 92.0 (84--99) & 89.3 (76--100) & 84.4 (68--96) \\
 & N & 76.3 (58--93) & 92.4 (85--100) & 89.7 (77--99) & 86.6 (70--98) \\
 & R & 75.0 (58--91) & 92.4 (82--100) & 89.3 (75--100) & 85.3 (69--97) \\\addlinespace
Descending & O & 71.9 (61--83) & 95.5 (88--100) & 96.9 (93--100) & 89.7 (81--98) \\
 & E & 73.7 (63--85) & 96.0 (89--100) & 98.2 (95--100) & 92.0 (86--98) \\
 & N & 70.5 (60--82) & 95.1 (87--100) & 97.3 (94--100) & 87.9 (81--95) \\
 & R & 73.2 (63--84) & 96.0 (89--100) & 97.3 (93--100) & 89.3 (84--95) \\\addlinespace
Yukon & ascending, UTM & 85.4 (74--96)$^{n}$ & 97.9 (92--100) & 100.0 (100--100) & 97.9 (92--100) \\
 & descending, UTM & 62.5 (47--79)$^{u}$ & 93.8 (85--100) & 97.9 (92--100) & 89.6 (79--98) \\
 & ascending, Equi7 & 79.2 (67--91)$^{n}$ & 89.6 (79--98) & 85.4 (74--96) & 66.7 (51--82) \\
 & descending, Equi7 & 72.9 (55--89) & 91.7 (81--100) & 100.0 (100--100) & 97.9 (92--100) \\\addlinespace
Iceland & ascending, UTM & 47.9 (36--60)$^{n}$ & 93.8 (85--100) & 97.9 (91--100) & 72.9 (58--87) \\
 & descending, UTM & 56.2 (40--73)$^{u}$ & 81.2 (71--91) & 87.5 (77--96) & 75.0 (60--88) \\
 & ascending, Equi7 & 50.0 (37--61)$^{n}$ & 89.6 (80--98) & 77.1 (61--91) & 72.9 (58--86) \\
 & descending, Equi7 & 58.3 (42--75)$^{u}$ & 75.0 (60--88) & 91.7 (82--98) & 83.3 (72--93) \\\addlinespace
Kamchatka & ascending, UTM & 50.0 (34--65)$^{n}$ & 85.4 (73--96) & 89.6 (78--98) & 81.2 (68--92) \\
 & descending, UTM & 52.1 (36--67)$^{u}$ & 85.4 (73--96) & 97.9 (92--100) & 85.4 (72--96) \\
 & ascending, Equi7 & 58.3 (43--73)$^{n}$ & 81.2 (67--93) & 91.7 (81--100) & 95.8 (88--100) \\
 & descending, Equi7 & 60.4 (43--76)$^{n}$ & 85.4 (73--96) & 83.3 (70--94) & 47.9 (32--64)$^{u}$ \\
\bottomrule
\end{tabular}
\end{table}

\begin{table}[pos=h!]
\centering\scriptsize
\setlength{\tabcolsep}{3.4pt}
\caption{Networks not trained with all mirrors and turns, or also told the direction: images or places with the right sign (\%), with 97.5\% intervals over groups or blocks. Labels: right, if nothing else is said; $^{i}$inverted.}
\label{tab:netintervalsb}
\resizebox{\linewidth}{!}{%
\begin{tabular}{llrrrrrr}
\toprule
 & & \multicolumn{3}{c}{U-Net} & \multicolumn{2}{c}{Copernicus-FM} & SSL4EO-S12 \\
\cmidrule(lr){3-5}\cmidrule(lr){6-7}\cmidrule(lr){8-8}
 & & as they are & the same, $4\times$ & east--west & as they are & all, direction & as they are \\
\midrule
Ascending & O & 99.1 (98--100) & 98.7 (96--100) & 100.0 (100--100) & 100.0 (100--100) & 100.0 (100--100) & 99.1 (98--100) \\
 & E & 97.3 (93--100) & 98.2 (96--100) & 99.1 (98--100) & 100.0 (100--100) & 100.0 (100--100) & 100.0 (100--100) \\
 & N & 4.0 (0--11)$^{i}$ & 6.7 (1--15)$^{i}$ & 1.8 (0--7)$^{i}$ & 3.1 (0--10)$^{i}$ & 100.0 (100--100) & 2.7 (0--9)$^{i}$ \\
 & R & 0.4 (0--2)$^{i}$ & 5.8 (2--12)$^{i}$ & 0.9 (0--4)$^{i}$ & 3.1 (0--10)$^{i}$ & 100.0 (100--100) & 5.8 (1--14)$^{i}$ \\\addlinespace
Descending & O & 100.0 (100--100) & 99.6 (99--100) & 100.0 (100--100) & 100.0 (100--100) & 100.0 (100--100) & 100.0 (100--100) \\
 & E & 100.0 (100--100) & 100.0 (100--100) & 100.0 (100--100) & 99.6 (98--100) & 100.0 (100--100) & 100.0 (100--100) \\
 & N & 0.9 (0--3)$^{i}$ & 8.9 (3--17)$^{i}$ & 2.7 (0--6)$^{i}$ & 9.4 (3--17)$^{i}$ & 100.0 (100--100) & 7.6 (2--14)$^{i}$ \\
 & R & 5.4 (1--11)$^{i}$ & 10.3 (4--18)$^{i}$ & 2.7 (0--6)$^{i}$ & 10.3 (3--19)$^{i}$ & 100.0 (100--100) & 6.7 (2--12)$^{i}$ \\\addlinespace
Yukon & ascending, UTM & 100.0 (100--100) & 100.0 (100--100) & 100.0 (100--100) & 100.0 (100--100) & 100.0 (100--100) & 100.0 (100--100) \\
 & descending, UTM & 100.0 (100--100) & 100.0 (100--100) & 100.0 (100--100) & 100.0 (100--100) & 100.0 (100--100) & 100.0 (100--100) \\
 & ascending, Equi7 & 0.0 (0--0)$^{i}$ & 0.0 (0--0)$^{i}$ & 0.0 (0--0)$^{i}$ & 2.1 (0--8)$^{i}$ & 100.0 (100--100) & 0.0 (0--0)$^{i}$ \\
 & descending, Equi7 & 100.0 (100--100) & 100.0 (100--100) & 100.0 (100--100) & 100.0 (100--100) & 100.0 (100--100) & 100.0 (100--100) \\\addlinespace
Iceland & ascending, UTM & 97.9 (92--100) & 97.9 (91--100) & 97.9 (92--100) & 100.0 (100--100) & 100.0 (100--100) & 100.0 (100--100) \\
 & descending, UTM & 97.9 (91--100) & 97.9 (91--100) & 95.8 (88--100) & 97.9 (91--100) & 100.0 (100--100) & 100.0 (100--100) \\
 & ascending, Equi7 & 2.1 (0--8)$^{i}$ & 2.1 (0--8)$^{i}$ & 2.1 (0--8)$^{i}$ & 2.1 (0--8)$^{i}$ & 100.0 (100--100) & 0.0 (0--0)$^{i}$ \\
 & descending, Equi7 & 100.0 (100--100) & 100.0 (100--100) & 100.0 (100--100) & 100.0 (100--100) & 100.0 (100--100) & 100.0 (100--100) \\\addlinespace
Kamchatka & ascending, UTM & 100.0 (100--100) & 95.8 (88--100) & 100.0 (100--100) & 97.9 (92--100) & 100.0 (100--100) & 97.9 (92--100) \\
 & descending, UTM & 100.0 (100--100) & 97.9 (92--100) & 100.0 (100--100) & 100.0 (100--100) & 100.0 (100--100) & 100.0 (100--100) \\
 & ascending, Equi7 & 100.0 (100--100) & 100.0 (100--100) & 100.0 (100--100) & 100.0 (100--100) & 100.0 (100--100) & 100.0 (100--100) \\
 & descending, Equi7 & 0.0 (0--0)$^{i}$ & 0.0 (0--0)$^{i}$ & 0.0 (0--0)$^{i}$ & 0.0 (0--0)$^{i}$ & 100.0 (100--100) & 0.0 (0--0)$^{i}$ \\
\bottomrule
\end{tabular}}
\end{table}

\begin{table}[pos=h!]
\centering\scriptsize
\setlength{\tabcolsep}{4pt}
\caption{Controls on the side of the light, added later (U-Net, 40 epochs, mean of three height maps): images or places with the right sign (\%), with 97.5\% intervals over groups or blocks, median $r$ and median size of the answers. Labels: right, if nothing else is said; $^{i}$inverted; $^{u}$unclear; $^{n}$no relief found. Kamchatka, ascending, on the Equi7 grid lies outside the range of angles of the rules and is only reported.}
\label{tab:controls}
\begin{tabular}{llrrrrrr}
\toprule
 & & \multicolumn{3}{c}{All mirrored north--south} & \multicolumn{3}{c}{Lower half only} \\
\cmidrule(lr){3-5}\cmidrule(lr){6-8}
 & & Right & $r$ & Size & Right & $r$ & Size \\
\midrule
Ascending & O & 3.6 (0--10)$^{i}$ & $-$0.96 & 0.91 & 99.6 (98--100) & 0.97 & 0.96 \\
 & E & 1.3 (0--4)$^{i}$ & $-$0.97 & 0.93 & 99.6 (98--100) & 0.97 & 0.95 \\
 & N & 98.7 (97--100) & 0.97 & 0.95 & 0.4 (0--2)$^{i}$ & $-$0.96 & 0.95 \\
 & R & 96.9 (92--100) & 0.97 & 0.94 & 0.4 (0--2)$^{i}$ & $-$0.96 & 0.96 \\\addlinespace
Descending & O & 1.3 (0--3)$^{i}$ & $-$0.97 & 0.92 & 100.0 (100--100) & 0.98 & 0.95 \\
 & E & 5.4 (2--10)$^{i}$ & $-$0.96 & 0.91 & 100.0 (100--100) & 0.98 & 0.95 \\
 & N & 100.0 (100--100) & 0.97 & 0.94 & 1.8 (0--6)$^{i}$ & $-$0.96 & 0.94 \\
 & R & 100.0 (100--100) & 0.98 & 0.95 & 0.9 (0--3)$^{i}$ & $-$0.96 & 0.94 \\\addlinespace
Yukon & ascending, UTM & 8.3 (0--19)$^{i}$ & $-$0.93 & 0.76 & 100.0 (100--100) & 0.97 & 0.94 \\
 & descending, UTM & 6.2 (0--16)$^{i}$ & $-$0.94 & 0.92 & 100.0 (100--100) & 0.97 & 0.98 \\
 & ascending, Equi7 & 100.0 (100--100) & 0.97 & 0.95 & 0.0 (0--0)$^{i}$ & $-$0.96 & 0.98 \\
 & descending, Equi7 & 0.0 (0--0)$^{i}$ & $-$0.91 & 0.91 & 100.0 (100--100) & 0.97 & 0.99 \\\addlinespace
Iceland & ascending, UTM & 8.3 (2--16)$^{i}$ & $-$0.91 & 0.79 & 97.9 (92--100) & 0.95 & 0.91 \\
 & descending, UTM & 10.4 (0--23)$^{i}$ & $-$0.92 & 0.87 & 93.8 (85--100) & 0.94 & 0.92 \\
 & ascending, Equi7 & 97.9 (92--100) & 0.96 & 0.95 & 0.0 (0--0)$^{i}$ & $-$0.95 & 0.96 \\
 & descending, Equi7 & 0.0 (0--0)$^{i}$ & $-$0.89 & 0.83 & 100.0 (100--100) & 0.96 & 0.96 \\\addlinespace
Kamchatka & ascending, UTM & 12.5 (4--24)$^{i}$ & $-$0.88 & 0.74 & 100.0 (100--100) & 0.96 & 0.93 \\
 & descending, UTM & 4.2 (0--11)$^{i}$ & $-$0.95 & 0.91 & 100.0 (100--100) & 0.96 & 0.94 \\
 & ascending, Equi7 & 0.0 (0--0)$^{i}$ & $-$0.90 & 0.83 & 100.0 (100--100) & 0.97 & 0.96 \\
 & descending, Equi7 & 100.0 (100--100) & 0.96 & 0.92 & 0.0 (0--0)$^{i}$ & $-$0.97 & 0.98 \\
\bottomrule
\end{tabular}
\end{table}

\begin{table}[pos=h!]
\centering\scriptsize
\setlength{\tabcolsep}{2.2pt}
\caption{The direction of the radar as an input of the U-Net (40 epochs, mean of three height maps), without mirrors and turns (added later), and with all of them. Columns and labels as in Table~\ref{tab:controls}.}
\label{tab:controlsdir}
\begin{tabular}{llrrrrrrrrr}
\toprule
 & & \multicolumn{3}{c}{As they are, with direction} & \multicolumn{3}{c}{The same, told the opposite} & \multicolumn{3}{c}{All mirrors and turns, with direction} \\
\cmidrule(lr){3-5}\cmidrule(lr){6-8}\cmidrule(lr){9-11}
 & & Right & $r$ & Size & Right & $r$ & Size & Right & $r$ & Size \\
\midrule
Ascending & O & 100.0 (100--100) & 0.98 & 0.97 & 0.0 (0--0)$^{i}$ & $-$0.97 & 0.93 & 99.6 (98--100) & 0.98 & 0.96 \\
 & E & 100.0 (100--100) & 0.98 & 0.97 & 0.0 (0--0)$^{i}$ & $-$0.96 & 0.96 & 100.0 (100--100) & 0.98 & 0.97 \\
 & N & 99.6 (98--100) & 0.96 & 0.97 & 0.0 (0--0)$^{i}$ & $-$0.98 & 0.96 & 99.6 (98--100) & 0.98 & 0.96 \\
 & R & 99.6 (98--100) & 0.97 & 0.94 & 0.0 (0--0)$^{i}$ & $-$0.98 & 0.96 & 99.6 (98--100) & 0.98 & 0.97 \\\addlinespace
Descending & O & 100.0 (100--100) & 0.98 & 0.97 & 0.0 (0--0)$^{i}$ & $-$0.96 & 0.96 & 100.0 (100--100) & 0.98 & 0.96 \\
 & E & 100.0 (100--100) & 0.98 & 0.96 & 0.0 (0--0)$^{i}$ & $-$0.97 & 0.94 & 100.0 (100--100) & 0.98 & 0.96 \\
 & N & 100.0 (100--100) & 0.97 & 0.95 & 0.0 (0--0)$^{i}$ & $-$0.98 & 0.96 & 100.0 (100--100) & 0.98 & 0.96 \\
 & R & 100.0 (100--100) & 0.97 & 0.97 & 0.0 (0--0)$^{i}$ & $-$0.98 & 0.97 & 100.0 (100--100) & 0.98 & 0.96 \\\addlinespace
Yukon & ascending, UTM & 100.0 (100--100) & 0.98 & 0.95 & 0.0 (0--0)$^{i}$ & $-$0.95 & 0.91 & 100.0 (100--100) & 0.98 & 0.96 \\
 & descending, UTM & 100.0 (100--100) & 0.98 & 0.98 & 0.0 (0--0)$^{i}$ & $-$0.95 & 0.98 & 100.0 (100--100) & 0.98 & 0.98 \\
 & ascending, Equi7 & 100.0 (100--100) & 0.92 & 0.87 & 0.0 (0--0)$^{i}$ & $-$0.97 & 0.95 & 100.0 (100--100) & 0.98 & 0.97 \\
 & descending, Equi7 & 100.0 (100--100) & 0.93 & 0.90 & 0.0 (0--0)$^{i}$ & $-$0.78 & 0.72 & 100.0 (100--100) & 0.96 & 0.93 \\\addlinespace
Iceland & ascending, UTM & 100.0 (100--100) & 0.98 & 0.95 & 0.0 (0--0)$^{i}$ & $-$0.94 & 0.90 & 100.0 (100--100) & 0.98 & 0.96 \\
 & descending, UTM & 100.0 (100--100) & 0.98 & 0.98 & 0.0 (0--0)$^{i}$ & $-$0.94 & 0.93 & 100.0 (100--100) & 0.98 & 0.97 \\
 & ascending, Equi7 & 100.0 (100--100) & 0.91 & 0.85 & 0.0 (0--0)$^{i}$ & $-$0.96 & 0.95 & 100.0 (100--100) & 0.98 & 0.97 \\
 & descending, Equi7 & 100.0 (100--100) & 0.92 & 0.89 & 0.0 (0--0)$^{i}$ & $-$0.71 & 0.59 & 100.0 (100--100) & 0.97 & 0.94 \\\addlinespace
Kamchatka & ascending, UTM & 100.0 (100--100) & 0.98 & 0.97 & 0.0 (0--0)$^{i}$ & $-$0.97 & 0.94 & 100.0 (100--100) & 0.98 & 0.96 \\
 & descending, UTM & 100.0 (100--100) & 0.98 & 0.97 & 0.0 (0--0)$^{i}$ & $-$0.96 & 0.97 & 100.0 (100--100) & 0.98 & 0.97 \\
 & ascending, Equi7 & 100.0 (100--100) & 0.76 & 0.57 & 100.0 (100--100) & 0.67 & 0.39 & 100.0 (100--100) & 0.98 & 0.95 \\
 & descending, Equi7 & 83.3 (70--96) & 0.32 & 0.35 & 0.0 (0--0)$^{i}$ & $-$0.94 & 0.82 & 100.0 (100--100) & 0.96 & 0.92 \\
\bottomrule
\end{tabular}
\end{table}

\begin{table}[pos=h!]
\centering\scriptsize
\setlength{\tabcolsep}{2.8pt}
\caption{Each network alone on the two map grids: places with the right sign (\%) for seeds 0 / 1 / 2 in the three combinations with the light from the upper half, and the range over the other nine and the three seeds. $^{u}$Unclear, $^{n}$no relief found; last column: how many of the 36 cases (three networks, twelve combinations) are unclear, and in how many no relief is found. Counted after the tests.}
\label{tab:gridseeds}
\begin{tabular}{lccccc}
\toprule
Training images & Yukon, asc. & Iceland, asc. & Kamchatka, desc. & Other nine & $u$, $n$ \\
\midrule
\multicolumn{5}{l}{\emph{U-Net from zero}} \\
as they are & 0.0 / 0.0 / 0.0 & 2.1 / 2.1 / 2.1 & 0.0 / 0.0 / 0.0 & 95.8--100.0 & 0, 0 \\
east--west mirror & 0.0 / 0.0 / 0.0 & 2.1 / 2.1 / 0.0 & 0.0 / 0.0 / 0.0 & 93.8--100.0 & 0, 0 \\
all mirrors and turns & 75.0$^{n}$ / 81.2 / 77.1$^{n}$ & 47.9$^{n}$ / 62.5$^{n}$ / 50.0$^{n}$ & 58.3$^{n}$ / 54.2$^{n}$ / 62.5$^{n}$ & 50.0--87.5 & 12, 20 \\
all mirrors and turns, with direction & 100.0 / 100.0 / 100.0 & 100.0 / 100.0 / 100.0 & 100.0 / 100.0 / 100.0 & 100.0 & 0, 0 \\
all mirrors and turns, $4\times$ & 89.6 / 93.8 / 91.7 & 87.5 / 83.3 / 83.3 & 79.2 / 81.2 / 85.4 & 66.7--97.9 & 1, 0 \\
as they are, $4\times$ & 0.0 / 0.0 / 2.1 & 4.2 / 2.1 / 2.1 & 0.0 / 0.0 / 0.0 & 95.8--100.0 & 0, 0 \\
all mirrored north--south & 100.0 / 100.0 / 100.0 & 97.9 / 97.9 / 97.9 & 100.0 / 100.0 / 100.0 & 0.0--16.7 & 0, 0 \\
as they are, with direction & 100.0 / 100.0 / 100.0 & 100.0 / 100.0 / 100.0 & 100.0 / 12.5 / 95.8 & 95.8--100.0 & 0, 0 \\
lower half only & 0.0 / 0.0 / 0.0 & 2.1 / 0.0 / 0.0 & 0.0 / 0.0 / 0.0 & 93.8--100.0 & 0, 0 \\
\multicolumn{5}{l}{\emph{Head on Copernicus-FM}} \\
as they are & 2.1 / 2.1 / 2.1 & 2.1 / 2.1 / 0.0 & 0.0 / 0.0 / 0.0 & 97.9--100.0 & 0, 0 \\
all mirrors and turns & 85.4 / 93.8 / 85.4 & 72.9 / 79.2 / 77.1 & 85.4 / 87.5 / 72.9 & 81.2--100.0 & 0, 0 \\
all mirrors and turns, with direction & 100.0 / 100.0 / 100.0 & 100.0 / 100.0 / 100.0 & 100.0 / 100.0 / 100.0 & 100.0 & 0, 0 \\
\multicolumn{5}{l}{\emph{Head on SSL4EO-S12}} \\
as they are & 0.0 / 0.0 / 0.0 & 0.0 / 0.0 / 0.0 & 0.0 / 0.0 / 0.0 & 97.9--100.0 & 0, 0 \\
all mirrors and turns & 62.5$^{u}$ / 68.8 / 62.5$^{u}$ & 72.9 / 81.2 / 72.9 & 47.9$^{u}$ / 43.8$^{u}$ / 47.9$^{u}$ & 66.7--97.9 & 5, 0 \\
\bottomrule
\end{tabular}
\end{table}

\begin{table}[pos=h!]
\centering\scriptsize
\setlength{\tabcolsep}{4pt}
\caption{The networks on all 936 test images, those with less than 100\,m of relief included: images with the right sign (\%), range over the two orientations and the two passes; range of $|\tilde r|$ over the eight cases; label of N and R in both passes. Counted after the tests.}
\label{tab:every}
\begin{tabular}{lcccl}
\toprule
Training images & O, E & N, R & $|\tilde r|$ & Label of N, R \\
\midrule
\multicolumn{5}{l}{\emph{U-Net from zero}} \\
as they are & 98.4--100.0 & 4.0--12.9 & 0.91--0.95 & inverted \\
east--west mirror & 99.4--100.0 & 4.7--7.2 & 0.90--0.95 & inverted \\
all mirrors and turns & 74.0--77.5 & 73.8--77.2 & 0.26--0.31 & right \\
all mirrors and turns, with direction & 99.8--100.0 & 99.8--100.0 & 0.97--0.97 & right \\
all mirrors and turns, $4\times$ & 88.7--94.2 & 88.9--93.8 & 0.82--0.84 & right \\
as they are, $4\times$ & 98.7--99.3 & 16.5--23.0 & 0.92--0.97 & inverted \\
all mirrored north--south & 6.0--16.2 & 97.7--100.0 & 0.91--0.96 & right \\
as they are, with direction & 100.0 & 99.8--100.0 & 0.94--0.97 & right \\
lower half only & 99.6--100.0 & 1.3--2.5 & 0.91--0.95 & inverted \\
\multicolumn{5}{l}{\emph{Head on Copernicus-FM}} \\
as they are & 98.8--99.8 & 18.8--23.0 & 0.79--0.91 & inverted \\
all mirrors and turns & 92.8--96.2 & 91.6--93.8 & 0.68--0.79 & right \\
all mirrors and turns, with direction & 100.0 & 100.0 & 0.90--0.91 & right \\
\multicolumn{5}{l}{\emph{Head on SSL4EO-S12}} \\
as they are & 98.6--99.6 & 15.4--24.6 & 0.86--0.92 & inverted \\
all mirrors and turns & 89.3--92.6 & 86.9--90.2 & 0.70--0.79 & right \\
\bottomrule
\end{tabular}
\end{table}

\begin{table}[pos=h!]
\centering\scriptsize
\setlength{\tabcolsep}{4pt}
\caption{Every Sentinel-1 scene on the Equi7 grid (all of 2023): places it covers and places with the right sign. 1: TerraMind; 2 to 6 and 9: U-Net trained on images as they are (2), all mirrored north--south (3), lower half only (4), as they are with the direction (5), all mirrors and turns with four times the steps (6), all mirrors and turns with the direction (9); 7 and 8: heads on Copernicus-FM and SSL4EO-S12, all mirrors and turns. Counted after the tests.}
\label{tab:scenes}
\begin{tabular}{llr*{9}{r}}
\toprule
Region, pass & Date & Places & 1 & 2 & 3 & 4 & 5 & 6 & 7 & 8 & 9 \\
\midrule
Yukon, ascending & 24 June & 39 & 0 & 0 & 39 & 0 & 39 & 34 & 34 & 26 & 39 \\
 & 24 June & 5 & 0 & 0 & 5 & 0 & 5 & 5 & 4 & 3 & 5 \\
 & 08 July & 4 & 0 & 0 & 4 & 0 & 4 & 4 & 3 & 3 & 4 \\
\addlinespace
Yukon, descending & 16 June & 48 & 48 & 48 & 0 & 48 & 48 & 44 & 48 & 47 & 48 \\
\addlinespace
Iceland, ascending & 16 June & 40 & 0 & 1 & 39 & 0 & 40 & 36 & 31 & 29 & 40 \\
 & 16 June & 3 & 0 & 0 & 3 & 0 & 3 & 3 & 2 & 2 & 3 \\
 & 23 June & 5 & 0 & 0 & 5 & 0 & 5 & 4 & 4 & 4 & 5 \\
\addlinespace
Iceland, descending & 16 June & 13 & 12 & 13 & 0 & 13 & 13 & 8 & 11 & 9 & 13 \\
 & 19 June & 10 & 10 & 10 & 0 & 10 & 10 & 8 & 9 & 8 & 10 \\
 & 21 June & 25 & 25 & 25 & 0 & 25 & 25 & 20 & 24 & 23 & 25 \\
\addlinespace
Kamchatka, ascending & 16 June & 33 & 33 & 33 & 0 & 33 & 33 & 27 & 30 & 32 & 33 \\
 & 16 June & 9 & 9 & 9 & 0 & 9 & 9 & 6 & 8 & 8 & 9 \\
 & 18 June & 1 & 1 & 1 & 0 & 1 & 1 & 1 & 1 & 1 & 1 \\
 & 10 August & 5 & 3 & 5 & 0 & 5 & 5 & 5 & 5 & 5 & 5 \\
\addlinespace
Kamchatka, descending & 17 June & 44 & 0 & 0 & 44 & 0 & 37 & 38 & 36 & 21 & 44 \\
 & 17 June & 2 & 0 & 0 & 2 & 0 & 2 & 1 & 2 & 0 & 2 \\
 & 24 June & 2 & 0 & 0 & 2 & 0 & 1 & 2 & 2 & 2 & 2 \\
\bottomrule
\end{tabular}
\end{table}

\begin{table}[pos=h!]
\centering\scriptsize
\setlength{\tabcolsep}{3pt}
\caption{Ten networks trained on images as they are, with the direction of the radar, each alone (T7 and T10): images or places with the right sign (\%), on the grids with 97.5\% intervals over blocks and the median $r$; for Kamchatka also the size of the answers (median). Images: range over O, E, N, R and both passes. Other eight: the combinations of the rule without the three with the light from the upper half.}
\label{tab:tenseeds}
\begin{tabular}{lcrrrrrrrcl}
\toprule
 & & \multicolumn{2}{c}{Yukon, asc., Equi7} & \multicolumn{2}{c}{Iceland, asc., Equi7} & \multicolumn{3}{c}{Kamchatka, desc., Equi7} & Other & \\
\cmidrule(lr){3-4}\cmidrule(lr){5-6}\cmidrule(lr){7-9}
Seed & Images & Right & $r$ & Right & $r$ & Right & $r$ & Size & eight & Network \\
\midrule
0 (T7) & 99.6--100.0 & 100.0 (100--100) & 0.91 & 100.0 (100--100) & 0.91 & 100.0 (100--100) & 0.77 & 0.61 & 100.0 & right \\
1 (T7) & 99.6--100.0 & 100.0 (100--100) & 0.91 & 100.0 (100--100) & 0.91 & 12.5 (2--24)$^{i}$ & $-$0.42 & 0.68 & 100.0 & inverts \\
2 (T7) & 99.6--100.0 & 100.0 (100--100) & 0.81 & 100.0 (100--100) & 0.79 & 95.8 (88--100) & 0.42 & 0.27 & 100.0 & right \\
3 & 99.6--100.0 & 100.0 (100--100) & 0.90 & 100.0 (100--100) & 0.88 & 100.0 (100--100) & 0.81 & 0.63 & 100.0 & right \\
4 & 99.6--100.0 & 100.0 (100--100) & 0.88 & 100.0 (100--100) & 0.85 & 100.0 (100--100) & 0.78 & 0.59 & 100.0 & right \\
5 & 99.6--100.0 & 100.0 (100--100) & 0.89 & 100.0 (100--100) & 0.89 & 81.2 (68--93) & 0.35 & 0.29 & 100.0 & right \\
6 & 99.6--100.0 & 100.0 (100--100) & 0.86 & 100.0 (100--100) & 0.86 & 93.8 (85--100) & 0.47 & 0.34 & 100.0 & right \\
7 & 99.6--100.0 & 100.0 (100--100) & 0.85 & 100.0 (100--100) & 0.86 & 97.9 (92--100) & 0.57 & 0.33 & 100.0 & right \\
8 & 99.6--100.0 & 100.0 (100--100) & 0.87 & 100.0 (100--100) & 0.86 & 100.0 (100--100) & 0.73 & 0.43 & 100.0 & right \\
9 & 99.6--100.0 & 100.0 (100--100) & 0.83 & 100.0 (100--100) & 0.79 & 100.0 (100--100) & 0.80 & 0.33 & 100.0 & right \\
\bottomrule
\end{tabular}
\end{table}

\begin{table}[pos=h!]
\centering\scriptsize
\setlength{\tabcolsep}{2pt}
\caption{The networks on the independent scenes (T9): places with the right sign (\%), with 97.5\% intervals over overpasses, read from the mean of the height maps of three networks. As in Table~\ref{tab:intervals}, a bootstrap interval has no width when all places agree. Upper half: Equi7, the pass lit from the upper half (72 places); other pass on Equi7: 64 places; UTM: 72 places each. $^{i}$Inverted, $^{n}$no relief found; the others are labelled right. Last column: the first set for each network alone.}
\label{tab:freshnets}
\begin{tabular}{lccccc}
\toprule
 & \multicolumn{2}{c}{Equi7} & \multicolumn{2}{c}{UTM} & Upper half, \\
\cmidrule(lr){2-3}\cmidrule(lr){4-5}
Training images & upper half & other pass & the same scenes & other pass & seeds 0 / 1 / 2 \\
\midrule
\multicolumn{6}{l}{\emph{U-Net from zero}} \\
as they are & 0.0 (0--0)$^{i}$ & 100.0 (100--100) & 97.2 (92--100) & 100.0 (100--100) & 0.0 / 1.4 / 0.0 \\
as they are, $4\times$ the steps & 1.4 (0--6)$^{i}$ & 100.0 (100--100) & 97.2 (92--100) & 98.6 (95--100) & 1.4 / 1.4 / 0.0 \\
east--west mirror & 0.0 (0--0)$^{i}$ & 100.0 (100--100) & 100.0 (100--100) & 100.0 (100--100) & 0.0 / 0.0 / 0.0 \\
lower half only & 0.0 (0--0)$^{i}$ & 100.0 (100--100) & 98.6 (94--100) & 100.0 (100--100) & 0.0 / 0.0 / 0.0 \\
all mirrored north--south & 100.0 (100--100) & 0.0 (0--0)$^{i}$ & 9.7 (3--18)$^{i}$ & 9.7 (3--17)$^{i}$ & 100.0 / 100.0 / 100.0 \\
as they are, with direction & 100.0 (100--100) & 100.0 (100--100) & 100.0 (100--100) & 100.0 (100--100) & 100.0 / 98.6 / 98.6 \\
all mirrors and turns & 79.2 (68--89)$^{n}$ & 79.7 (67--91)$^{n}$ & 84.7 (75--93) & 76.4 (66--86)$^{n}$ & 76.4 / 73.6$^{n}$ / 77.8$^{n}$ \\
all mirrors and turns, $4\times$ & 90.3 (82--97) & 85.9 (75--95) & 91.7 (83--99) & 88.9 (81--96) & 87.5 / 87.5 / 91.7 \\
all mirrors and turns, with direction & 100.0 (100--100) & 100.0 (100--100) & 100.0 (100--100) & 100.0 (100--100) & 100.0 / 100.0 / 100.0 \\
\multicolumn{6}{l}{\emph{Head on Copernicus-FM}} \\
as they are & 0.0 (0--0)$^{i}$ & 100.0 (100--100) & 100.0 (100--100) & 100.0 (100--100) & 0.0 / 0.0 / 0.0 \\
all mirrors and turns & 84.7 (75--93) & 96.9 (91--100) & 98.6 (94--100) & 98.6 (94--100) & 86.1 / 86.1 / 83.3 \\
all mirrors and turns, with direction & 100.0 (100--100) & 100.0 (100--100) & 100.0 (100--100) & 100.0 (100--100) & 100.0 / 100.0 / 100.0 \\
\multicolumn{6}{l}{\emph{Head on SSL4EO-S12}} \\
as they are & 1.4 (0--6)$^{i}$ & 100.0 (100--100) & 100.0 (100--100) & 100.0 (100--100) & 1.4 / 1.4 / 1.4 \\
all mirrors and turns & 72.2 (60--83) & 92.2 (82--100) & 88.9 (81--96) & 91.7 (84--98) & 70.8 / 72.2 / 75.0 \\
\bottomrule
\end{tabular}
\end{table}

\begin{table}[pos=h!]
\centering\footnotesize
\caption{Gain by mirrors and turns: relief with its sign ($r$ times the size of the answer, $+1$ for the true relief, $-1$ for its mirror image) with all mirrors and turns minus the same with images as they are, so that a gain of $+2$ corresponds to going from the exact negative of the true relief to the true relief, mean over the test images, with 97.5\% intervals. The row with four times the steps compares two networks that both had them. For the U-Net and Copernicus-FM this was the measure of the test; for the other two it was counted afterwards.}
\label{tab:gain}
\begin{tabular}{lrrrr}
\toprule
 & \multicolumn{2}{c}{Ascending} & \multicolumn{2}{c}{Descending} \\
\cmidrule(lr){2-3}\cmidrule(lr){4-5}
 & N & R & N & R \\
\midrule
U-Net from zero & 0.91 (0.82--1.00) & 0.95 (0.87--1.04) & 0.90 (0.85--0.95) & 0.86 (0.79--0.93) \\
U-Net, $4\times$ the steps & 1.32 (1.22--1.44) & 1.34 (1.21--1.48) & 1.33 (1.16--1.46) & 1.34 (1.16--1.49) \\
Head on Copernicus-FM & 1.18 (1.04--1.32) & 1.17 (1.03--1.32) & 1.20 (1.07--1.31) & 1.20 (1.05--1.32) \\
Head on SSL4EO-S12 & 1.17 (0.98--1.33) & 1.13 (0.93--1.29) & 1.12 (1.01--1.22) & 1.16 (1.08--1.24) \\
\bottomrule
\end{tabular}
\end{table}

\section{The direction of the radar as an input}
\label{sec:longdirection}

With all mirrors and turns and the direction, 99.6 to 100.0\% of the test images are right for the U-Net and 100.0\% for the head on Copernicus-FM, and the size of the answers is back to 0.96 and 0.94 of the true relief. The control shows that the direction is really used. Told the opposite direction, the same methods, each the mean of three networks, turn every test image and every place upside down (no image and no place right). In training the direction is computed for a nominal distance from the track, so errors of a few degrees are part of the test; larger errors were not tried. Angles that the training had shown, mirrors and turns included: of the 72 independent places lit from the upper half, nine (west of Ireland six, Alborz three) have light within 0.4\dg{} of one and 26 within 5\dg; in the three regions the nearest is 4.6\dg{} away.

Are the mirrors and turns needed at all when the direction is given? In a control added later the U-Net was trained on images as they are, with the direction as the only addition. We expected it to go on inverting (80\% in the log), because in such a training the light never leaves the lower half. This did not happen. 99.6 to 100.0\% of the test images are right in every orientation, and all twelve combinations on the two grids are labelled right (the rule counts eleven, because Kamchatka, ascending, on Equi7 lies outside the range of angles). By this rule, which looks at the mean of three networks, the direction alone is enough. This holds for the angles that we tested; light from close to the upper edge of the image was not among them. The relief gets weaker as the light moves away from the directions of the training. With the light 23\dg{} to 27\dg{} above the line, on the ascending passes of Yukon and Iceland on the Equi7 grid, all places are right and the median $r$ is 0.91 to 0.92. In Kamchatka, descending, with the light 43\dg{} to 44\dg{} above the line, only 83.3\% of the places are right, with a median $r$ of 0.32 and 0.35 of the true size. This was the planned reading. Counting each network alone afterwards showed a disagreement that the mean hides: taken alone, two of the three networks are right at 100.0 and 95.8\% of these places and the third at 12.5\%, so it still inverts them. Three networks are few, so we trained seven more with other random seeds, with a rule for single networks that was fixed before their training. All seven are right in each of the 19 cases of the rule (the eight sets of test images and the eleven combinations on the grids); we had expected at least one to invert (80\% in the log). For most of them Kamchatka, descending, is the weakest case as well, with 81.2 to 100.0\% of the places and a median $r$ of 0.35 to 0.81 (Table~\ref{tab:tenseeds}). In all, nine of ten networks are labelled right in all 19 cases and one inverts one combination. In Kamchatka, descending, the answers of the ten have only 0.27 to 0.68 of the true size, six of them less than half, also where all places are right. These intervals treat blocks of places as independent. Counted afterwards with whole scenes as the unit, the mean of the three networks of T7 keeps the label right in eleven of the twelve combinations, but not in Kamchatka, descending (interval 50 to 100\%), where three scenes hold all places; of the ten networks alone, the one that inverts and one more are unclear there. On the independent scenes, where the light reaches 45\dg{} above the line, each of the ten networks alone is right at 98.4\% of the places or more in all four sets; the seven later ones were looked at there afterwards. With mirrors and turns as well, the numbers for Kamchatka, descending, are 100.0\%, 0.96 and 0.92, and each of the three networks alone is right at every place on both grids (Table~\ref{tab:gridseeds}).

Told the opposite direction, the network without mirrors and turns inverts every test image and every place in eleven of the twelve combinations. In the twelfth, Kamchatka ascending on the Equi7 grid, where the light lies more than 60\dg{} below the line, the mean of the three networks stays right: so far from the training directions the input no longer decides (Table~\ref{tab:controlsdir}).

A possible explanation, which we did not test, is that this network uses only part of the direction. In its training $\cos\psi$ hardly changes, and $\sin\psi$ tells whether the radar stands on the left or on the right. This is what the network otherwise has to find in the image, and it stays true when the image is mirrored north--south. It does not explain by itself where the network fails. The two weak combinations, both in Kamchatka, are those whose light is furthest from any light of the training, 46\dg{} to 52\dg{} away; in the other ten it is at most 35\dg{} away. But this cannot be the whole reason: on the independent scenes, nine places are lit from 45\dg{} to 53\dg{} away from the training as well, and all of them are right, with a median $r$ of 0.84 (counted afterwards for the mean of the first three networks).

\section{The cue in the image (T5)}
\label{sec:longcue}

\emph{The same U-Net with four times the training steps.} The cue is shown. This network knows nothing but our 1{,}824 training images and their heights. It is right on 91.1 to 96.0\% of the test images in every orientation, with a median $r$ of 0.90 to 0.91, and all 12 combinations on the two map grids are labelled right, with
75.0 to 97.9\% of the places. Our prediction had given this outcome 15\%. The weak result after 40 epochs was therefore mostly a matter of too short a training.

\emph{The same head on SSL4EO-S12.} This encoder saw Sentinel-1 images only. Its images come from the same source as our test images, so it may have seen the test images themselves, although without heights. The cue is shown: 84.4 to 92.0\% of the test images are right in every orientation, with a median $r$ of 0.80 to 0.85, and
11 of the 12 combinations on the two map grids are labelled right, with 66.7 to 97.9\% of the places. The weakest of these labels, for Yukon ascending on the Equi7 grid, rests on an interval of 51 to 82\% (Table~\ref{tab:netintervals}); the exact binomial interval would include one half, but the verdict would stand without it. With whole scenes as the unit, counted afterwards, 10 combinations are left for the U-Net and 10 for this head, exactly the number that was needed, so there the verdict has no room left. The images on the two grids are other scenes of other places, drawn by us; there the network is weaker. The twelfth combination, Kamchatka descending on the Equi7 grid, is at chance (47.9\%).

\section{Images with 20\,m pixels (T4) and the published Equi7 product (T4b, not testable)}
\label{sec:published}

Sentinel-1 images are published on the Equi7 grid as single passes, but with 20\,m pixels (collection SENTINEL1\_SIG0\_20M of TU Wien and EODC). Before using them we asked whether TerraMind can read 20\,m images at all. On 40 tuning images averaged to 20\,m and enlarged again, it was right in 72.5\% with a median $r$ of
0.34, against 97.5\% and 0.98 at 10\,m. The limit was 90\%. Mirrored north--south they gave 45.0\% with a median $r$ of $-$0.12, so at this pixel size there is hardly any relief to invert. This agrees with the finding that relief is read from fine detail. The U-Net below has the lower limit of 80\%, which was set for networks that we train. TerraMind could therefore not be tested on the published product, and we found no published 10\,m product of single passes, without correction of the terrain brightness, on a grid that is not north-up.

The U-Net was trained again on images with 20\,m pixels (three seeds, mean of their height maps; 89.5\% of the tuning images right) and read images of the collection SENTINEL1\_SIG0\_20M (TU Wien and EODC, summer 2023) exactly as published. Four controls had to be right: the descending pass in the Alaska Range on the published grid, and the three main scenes turned to UTM.
The first of them was right at 62.2\% of the places (interval 45 to 77\%), which is labelled unclear, so the test gives no claim. After the fact we note that the same network is also unclear for this pass on UTM (66.7\%), which points to a weakness of the
network in this region and not to the grid. We did not repeat the test. The rule also asked for the test images of T3 at 20\,m: the network was right in 89.3 to 93.3\% of them with the light from the lower half and in 34.4 to 41.1\% with the light from the upper half. All four of the latter are labelled unclear, not inverted (Table~\ref{tab:own20}), so at this pixel size the network does not show the error clearly on our own images either. In the Alps and in Norway the light of the ascending pass lies almost on the horizontal line; these cells were kept apart from the verdict from the start. The direction of the light read from the brightness of the published images differs from the computed one by 10.1\dg{} in Koryak, descending, 6.1\dg{} in Alaska, ascending, and 5.2\dg{} in Japan, the three main sets, and by 6.1\dg{} in Norway, ascending. This was not a gate here; the first gate of T2b2 allowed 5\dg. For completeness: on the published images the three combinations predicted to be inverted were inverted (20.8, 8.3 and 2.1\% right; Table~\ref{tab:published}), and the network that is told the direction of the radar was right at 91.1 to 100.0\% of the places in all nine sets and wrong at nearly all of them when told the opposite direction. The test gives no claim all the same.

\begin{table}[pos=h!]
\centering\scriptsize
\setlength{\tabcolsep}{4pt}
\caption{Places with the right sign (\%) for the U-Net trained at 20\,m. Light: median angle below the horizontal line on Equi7.}
\label{tab:published}
\begin{tabular}{lllrrrrrrl}
\toprule
 & & & & & \multicolumn{2}{c}{As they are} & \multicolumn{2}{c}{With direction, published} & \\
\cmidrule(lr){6-7}\cmidrule(lr){8-9}
Region & Pass & Role & Places & Light (\dg) & published & UTM & told right & told opposite & Label \\
\midrule
Alaska Range & ascending & main & 48 & $-$32 & 20.8 & 81.2 & 97.9 & 0.0 & inverted \\
Koryak Mountains & descending & main & 48 & $-$53 & 8.3 & 85.4 & 100.0 & 0.0 & inverted \\
Japanese Alps & descending & main & 48 & $-$20 & 2.1 & 89.6 & 100.0 & 0.0 & inverted \\
Alaska Range & descending & control & 45 & $+$55 & 62.2 & 66.7 & 91.1 & 4.4 & unclear \\
Koryak Mountains & ascending & reported & 48 & $+$78 & 95.8 & 100.0 & 100.0 & 0.0 & right \\
\"Otztal Alps & ascending & apart & 23 & $+$0 & 60.9 & 100.0 & 100.0 & 0.0 & unclear \\
\"Otztal Alps & descending & apart & 25 & $+$20 & 92.0 & 76.0 & 100.0 & 0.0 & right \\
Jotunheimen & ascending & apart & 48 & $-$4 & 60.4 & 75.0 & 100.0 & 0.0 & unclear \\
Jotunheimen & descending & apart & 48 & $+$24 & 91.7 & 70.8 & 100.0 & 2.1 & right \\
\bottomrule
\end{tabular}
\end{table}

\begin{table}[pos=h!]
\centering\footnotesize
\caption{The same network, trained on images as they are at 20\,m, on the test images of T3 at 20\,m: images with the right sign (\%), 97.5\% intervals over groups. $^{u}$Unclear; the others are labelled right.}
\label{tab:own20}
\begin{tabular}{lrrrr}
\toprule
Pass & O & E & N & R \\
\midrule
Ascending & 91.1 (77--100) & 89.3 (76--99) & 34.4 (21--52)$^{u}$ & 41.1 (25--61)$^{u}$ \\
Descending & 93.3 (83--100) & 91.5 (84--97) & 40.2 (28--52)$^{u}$ & 37.9 (26--51)$^{u}$ \\
\bottomrule
\end{tabular}
\end{table}

\section{The error in a user's units (made after the results were known)}
\label{sec:userunits}

This analysis was made after the results were known and restates the inversion in other units; it is not a separate finding. We took the river network from the true heights and compared it with the heights generated by TerraMind, to which the plane of the true heights was added back, because the generated heights have lost it; this favours the model. In the three failing combinations, 66 to 87\% of the river cells are drawn
\emph{above} the ground around them, against 12 to 28\% for the same scenes on UTM and 9 to 22\% after the repair. An earlier plan had asked for at least 75\% in this quantity and in a second one (the first two rows of Table~\ref{tab:user}) on Equi7, and at most 25\% on UTM. It was never fixed as a rule. Iceland misses these limits, and the second quantity misses the first of them everywhere. Three further quantities are in the table; one shows no difference, and one was added for that reason.

Rivers were derived from the true heights (30\,m cells, pits filled, flow to one of eight neighbours, a river starts at 0.1\,km$^2$).

\begin{table}[pos=h!]
\centering\scriptsize
\setlength{\tabcolsep}{4pt}
\caption{Share (\%, mean over 48 places) for the three failing combinations. Fix: after the repair. $^{a}$Added after the third row had shown no difference: upside down, low ground stays low against its river, and it is the hills that sink below it.}
\label{tab:user}
\begin{tabular}{l*{9}{r}}
\toprule
 & \multicolumn{3}{c}{Yukon, ascending} & \multicolumn{3}{c}{Iceland, ascending} & \multicolumn{3}{c}{Kamchatka, descending} \\
\cmidrule(lr){2-4}\cmidrule(lr){5-7}\cmidrule(lr){8-10}
 & UTM & Equi7 & Fix & UTM & Equi7 & Fix & UTM & Equi7 & Fix \\
\midrule
river cells drawn above the ground within 500\,m & 13 & 84 & 9 & 28 & 66 & 22 & 12 & 87 & 12 \\
rivers that arrive higher after 500\,m & 8 & 37 & 5 & 8 & 19 & 8 & 1 & 31 & 1 \\
low ground placed more than 15\,m above its river & 7 & 8 & 6 & 14 & 18 & 10 & 8 & 8 & 6 \\
hills placed less than 15\,m above their river$^{a}$ & 7 & 83 & 1 & 12 & 42 & 5 & 5 & 81 & 3 \\
\bottomrule
\end{tabular}
\end{table}

\section{Changing the sign, and common ground (made after the results were known)}
\label{sec:negation}

Both analyses use the stored answers of TerraMind for the 72 independent places in the pass lit from the upper half (T9). The measures and their reading were fixed before the numbers were computed. No label of a test is changed.

\paragraph{Changing the sign} The plane is removed from the answer on the Equi7 grid and the sign of the rest is changed. Like the mirror, this uses only the direction of the light. The main measure is the root mean square error without the plane, compared place by place. The error after the change of sign minus that after the mirror has a median of 3.0\,m (97.5\% interval over overpasses 1.7 to 5.9\,m); the mirror is better at 55 places and worse at 17. The advantage is not general: in the Zagros the median error is 17.5\,m after the change of sign and 28.2\,m after the mirror (Table~\ref{tab:negationregions}). Most of the repair is therefore the sign itself. A flat answer stays flat and counts as not right.

\paragraph{Common ground} The windows on the two grids are turned against each other, so their corners show different ground. We scored all answers again in a disc of 1\,km radius around the centre of each window, with the plane fitted inside the disc. The two centres differ by at most about two pixels (20\,m) along each axis, so the discs show almost the same ground. All counts of right signs stay the same (Table~\ref{tab:negation}), and the difference between the change of sign and the mirror is 2.2\,m (1.7 to 5.4\,m). The model itself still saw the different corners.

\begin{table}[pos=h!]
\centering\footnotesize
\setlength{\tabcolsep}{4pt}
\caption{TerraMind on the independent scenes, pass lit from the upper half: places with the right sign, median $r$, median size of the answers and median error (m), in the whole window and in the nearly common disc.}
\label{tab:negation}
\begin{tabular}{l*{8}{r}}
\toprule
 & \multicolumn{4}{c}{Whole window} & \multicolumn{4}{c}{Disc of 1\,km radius} \\
\cmidrule(lr){2-5}\cmidrule(lr){6-9}
 & Right & $r$ & Size & Error & Right & $r$ & Size & Error \\
\midrule
UTM & 71/72 & 0.976 & 0.85 & 15.4 & 71/72 & 0.965 & 0.84 & 13.1 \\
Equi7 & 0/72 & $-$0.968 & 0.79 & 105.9 & 0/72 & $-$0.964 & 0.76 & 82.8 \\
Equi7, sign changed & 71/72 & 0.968 & 0.79 & 20.3 & 71/72 & 0.964 & 0.76 & 18.9 \\
Equi7, mirror & 72/72 & 0.980 & 0.85 & 15.4 & 72/72 & 0.978 & 0.83 & 13.4 \\
\bottomrule
\end{tabular}
\end{table}

\begin{table}[pos=h!]
\centering\footnotesize
\caption{The same by region, whole window: median error (m) and median $r$. Last column: places at which the mirror has a smaller error than the change of sign.}
\label{tab:negationregions}
\begin{tabular}{l*{7}{r}}
\toprule
 & \multicolumn{4}{c}{Error (m)} & \multicolumn{2}{c}{$r$} & Mirror \\
\cmidrule(lr){2-5}\cmidrule(lr){6-7}
Region & UTM & Equi7 & Sign changed & Mirror & Sign changed & Mirror & better \\
\midrule
Brooks Range & 44.9 & 132.0 & 31.5 & 20.5 & 0.94 & 0.98 & 4/6 \\
Alaska Peninsula & 21.6 & 81.0 & 23.9 & 18.9 & 0.95 & 0.98 & 5/6 \\
Hawaii & 13.6 & 76.9 & 27.7 & 14.1 & 0.94 & 0.97 & 6/6 \\
Azores & 13.6 & 89.1 & 16.6 & 15.2 & 0.95 & 0.97 & 2/6 \\
West of Ireland & 8.3 & 70.0 & 24.0 & 9.1 & 0.90 & 0.99 & 6/6 \\
Zagros & 35.6 & 83.4 & 17.5 & 28.2 & 0.96 & 0.84 & 3/6 \\
Alborz & 17.7 & 159.2 & 24.0 & 21.1 & 0.99 & 0.98 & 4/6 \\
Kolyma & 28.9 & 94.3 & 26.5 & 22.0 & 0.97 & 0.97 & 4/6 \\
Verkhoyansk & 19.0 & 69.7 & 17.6 & 12.3 & 0.97 & 0.98 & 5/6 \\
Sakhalin & 11.1 & 125.3 & 16.9 & 15.9 & 0.98 & 0.98 & 5/6 \\
Sikhote-Alin & 12.3 & 129.2 & 19.4 & 13.7 & 0.98 & 0.99 & 6/6 \\
Honshu & 17.1 & 123.1 & 17.9 & 16.6 & 0.97 & 0.98 & 5/6 \\
\bottomrule
\end{tabular}
\end{table}

\end{document}